\documentclass[10pt,twocolumn,letterpaper]{article}

\usepackage[pagenumbers]{cvpr} 

\usepackage{amsmath,amssymb,amsfonts}
\usepackage{booktabs}
\usepackage{algorithm,algorithmic}
\usepackage{multirow}
\usepackage{array}
\usepackage{tabularx}
\usepackage{graphicx}
\usepackage{enumitem}
\usepackage{xspace}
\usepackage[table,dvipsnames]{xcolor}
\usepackage{tcolorbox}
\tcbuselibrary{skins,breakable}
\usepackage{tikz}
\usepackage{bbm}
\usepackage{wrapfig} 
\usetikzlibrary{positioning,arrows.meta,fit,backgrounds}

\definecolor{barcolor}{RGB}{223,243,238}    
\definecolor{barframe}{RGB}{150,200,185}    
\definecolor{bartext}{RGB}{38,110,95}       
\definecolor{barlight}{RGB}{241,250,247}    

\usepackage{xcolor}
\definecolor{memorycolor}{RGB}{0,130,115}
\definecolor{controlcolor}{RGB}{140,75,170}
\definecolor{memorybg}{RGB}{225,243,239}
\definecolor{controlbg}{RGB}{242,232,246}
\colorlet{tableshade}{barcolor}
\newcommand{\oursrow}{\rowcolor{barcolor}}  

\definecolor{gainlow}{RGB}{241,250,247}
\definecolor{gainmid}{RGB}{223,243,238}
\definecolor{gainhigh}{RGB}{196,232,222}
\newcommand{\gain}[1]{{\setlength{\fboxsep}{1.2pt}%
  \ifdim #1pt<1pt \colorbox{gainlow}{(#1)}%
  \else\ifdim #1pt<1.5pt \colorbox{gainmid}{(#1)}%
  \else \colorbox{gainhigh}{(#1)}\fi\fi}}
\providecommand{\drop}[1]{{\setlength{\fboxsep}{1.2pt}\colorbox{gray!12}{\textcolor{gray}{(#1)}}}}

\newtcolorbox{discussionbox}{
  colback=barlight,
  colframe=barframe,
  boxrule=0.5pt,
  arc=4pt,
  left=6pt, right=6pt, top=5pt, bottom=5pt
}

\definecolor{gradstart}{RGB}{33,90,175}    
\definecolor{gradend}{RGB}{38,160,105}    
\ExplSyntaxOn
\int_new:N \l__grad_n_int
\int_new:N \l__grad_i_int
\NewDocumentCommand{\gradtext}{m}{
  \int_set:Nn \l__grad_n_int { \tl_count:n {#1} }
  \int_zero:N \l__grad_i_int
  \tl_map_inline:nn {#1} {
    \textcolor{gradend!\int_eval:n { \int_compare:nNnTF {\l__grad_n_int} > {1}
        { 100 * \l__grad_i_int / (\l__grad_n_int - 1) } {0} }!gradstart}{##1}
    \int_incr:N \l__grad_i_int
  }
}
\ExplSyntaxOff
\newcommand{\method}{\gradtext{Spinner}\xspace}
\newcommand{\vect}[1]{\mathbf{#1}}
\newcommand{\Smem}{\vect{S}}
\newcommand{\Hpatch}{\vect{E}}
\newcommand{\Mmask}{\vect{M}}

\definecolor{cvprblue}{rgb}{0.21,0.49,0.74}
\usepackage[pagebackref,breaklinks,colorlinks,allcolors=cvprblue]{hyperref}

\title{Light the Corners: Slot-Memories Control Information Highways over Loops}

\author{
Shan Zhang$^{1,2}$ \quad
Stephen Gould$^{1,3}$\quad
Anton van den Hengel$^{1,2}$ \\[6pt]
$^{1}$Metacognition AI \quad
$^{2}$Adelaide University \quad
$^{3}$Australian National University\\[6pt]
\texttt{\{shan,steve,anton\}@metacognitionai.com}
}

\begin{document}
\maketitle
\begin{abstract}
Standard Transformers process every input through a fixed-depth stack, but harder problems or complex physical dynamics may require multiple iterations to reach a solution. Looped Transformers enable this by repeatedly applying shared layers to hidden states before making a final prediction. However, plain loops lack explicit control over what information to retain or update across iterations, leading to residual-state explosion. 
Moreover, they lack memory to preserve information and pointers to selectively access hidden representations. In theoretical computer science, \textbf{memory, pointers, and control states} form the fundamental components of a Turing machine's computational configuration. Recursive computation therefore needs not simply more depth but a new model configuration. We thus propose \method,  a looped Transformer with (1) \textbf{slot-based memory}, updated through a GRU to selectively retain past information and incorporate new observations; (2) \textbf{pointers}, which use masked cross-attention to direct memory slots toward distinct representations; and (3) \textbf{controllers}, which learn layer-wise residual gates to regulate information flow across loops. We instantiate \method in LeWorldModel (LeWM) and evaluate it on 2D and 3D control tasks (+1.5\%–4.3\% SR). Our method remains stable as the planning horizon increases (5-20) or the visual conditions shift (noise, brightness, object colors, and backgrounds), while the baseline LeWM degrades substantially.  We further extend \method to large language models (LLMs), freezing the pretrained LLMs and learning only the memory updates and control states. Our method consistently improves performance across three QA benchmarks, whereas plain looping degrades performance. Project page: {\hypersetup{urlcolor=gradstart}\url{https:/metacognitionai.github.io/Spinner/}}.
\end{abstract}    
\section{Introduction}
\label{sec:intro}

The Transformer architecture~\cite{vaswani2017attention} processes each input through a fixed-depth stack of layers, regardless of problem difficulty. Many problems, however, require iterative computation, \eg, progressively refining a solution in numerical optimization~\cite{nocedal2006numerical} or simulating physical dynamics through successive time steps~\cite{hairer1993solving}. Looped Transformers~\cite{dehghani2019universal,prairie2026parcae} allow additional computation by repeatedly applying shared layers to hidden states before prediction. Since layers share parameters, additional loops increase computation without increasing the parameter count, making them attractive for memory-constrained settings and edge deployment~\cite{prairie2026parcae}.

\begin{figure}[t]
\centering
\includegraphics[width=\columnwidth]{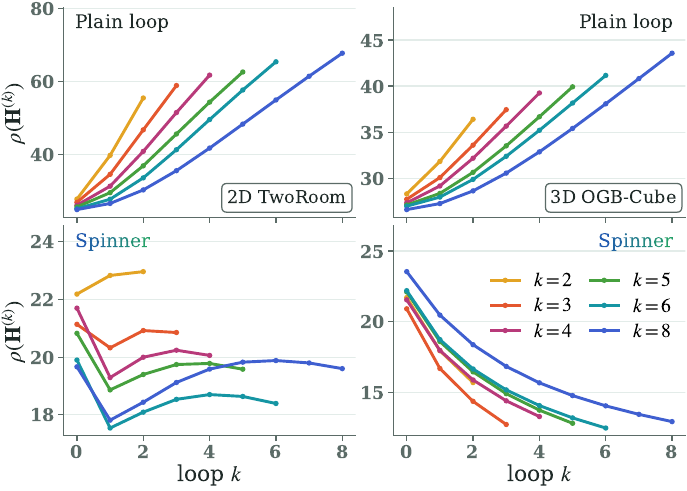}
\caption{{Residual-state growth across loops.}
At pass $k$, $\mathbf{H}^{(k)}\in\mathbb{R}^{3\times D}$ stacks the recurrent vectors at three context positions ($k{=}0$ is the loop input). We report the spectral norm $\rho(\mathbf{H}^{(k)})=\sigma_{\max}(\mathbf{H}^{(k)})$; a rise across passes indicates amplification along the dominant hidden-state direction. Each curve stops at its trained loop count; the $k{=}8$ model runs through pass 8.}
\label{fig:intro_state}
\vspace{-0.5cm}
\end{figure}

\begin{figure}[t]
\centering
\includegraphics[width=\columnwidth]{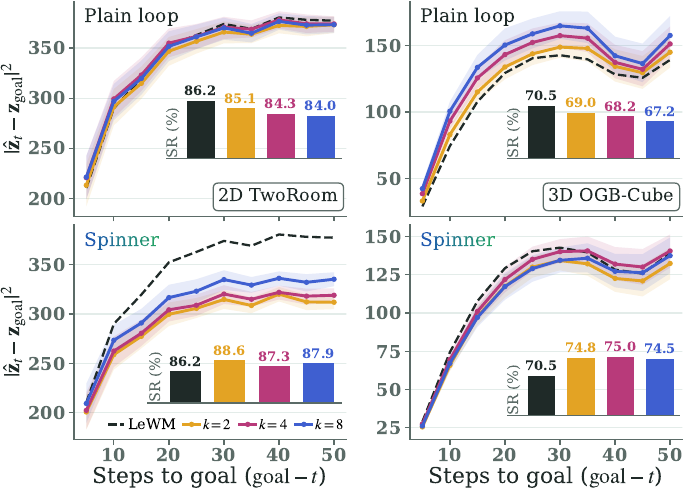}
\caption{ Mean squared distance $||\hat{z}_t-{z}_{\mathrm{goal}}||^2$ between predicted embeddings of the current and goal clips over steps to goal (goal $-t$; averaged over 200 episodes). Insets show the final planning success rates (SR) for base LeWM~\cite{lewm2026} and each looped variant.}
\label{fig:intro_goal}
\vspace{-0.3cm}
\end{figure}

More loops, however, do not necessarily improve performance. Standard residual connections accumulate layer outputs with fixed weights (all 1), which can lead to uncontrolled hidden-state growth and dilute the contribution of individual layers~\cite{chen2026attnres,srivastava2015highway}. In a looped Transformer, the same layers repeatedly update a shared residual stream, so this accumulation may become more pronounced. We use the spectral norm (the largest singular value) of recurrent hidden states ($\mathbf{H}$) to measure growth across loops. Each variant is trained with a fixed number of loops $k$. During inference, the recurrent states undergo $k$ iterations before producing the prediction embedding ($\mathbf{z}$), and we measure the spectral norm of the intermediate states at each iteration $\rho(\mathbf{H}^{(k)})$. In plain loops\footnote{We refer to a plain loop as repeating shared Transformer layers without modifying their standard residual connections.}, it increases with each iteration (\cref{fig:intro_state}), indicating increasingly severe residual-state explosion. This expansion is also associated with lower planning success rates (SR), with drops of 2.2\% on 2D TwoRoom and 3.3\% on 3D OGB-Cube (\cref{fig:intro_goal}). 
Further evidence is the higher current-to-goal embedding MSE between $\hat{z}_t$ and ${z}_{\mathrm{goal}}$ relative to the baseline LeWorldModel (LeWM)~\cite{lewm2026}.


Residual-state explosion calls for control over the information highway across loops. At each repeated layer, the model should decide how much of the previous state to keep and how much of the new transformation to admit, instead of accumulating everything. To make that decision, a controller thus needs relevant information and a way to select it. A Turing machine separates a memory tape, a head position that selects what to read, and a control state that determines the next step~\cite{turing1936,sipser2012}. This memory--pointer--control separation motivates \method: (1) \textbf{Slot-based memories} are parametric, consisting of a fixed set of learnable slots updated by a GRU to selectively retain or overwrite stored contents~\cite{cho2014gru}.  Unlike external storage (\eg, natural language in Markdown), which grows with past episodes and affects forward computation through retrieved context (in-context learning)~\cite{bo2026vilomem,yeo2026worldmm,dang2025externalmemory}, our memories are trained end to end as part of the model, stay fixed in size, and directly steer the information highways within the model's layers; (2) \textbf{Pointers} use nested masks to direct memory slots toward different visual regions, while learned attention weights choose which features each slot reads; (3) \textbf{Controllers} then make the decision ($\vect{g}_\ell\odot\text{residual}+(\vect{1}-\vect{g}_\ell)\odot\text{update}$). They utilize memories to generate layer-wise gates $\vect{g}_\ell$ that regulate the residual state in each loop.

\begin{figure*}[t]
\centering
\includegraphics[width=\textwidth]{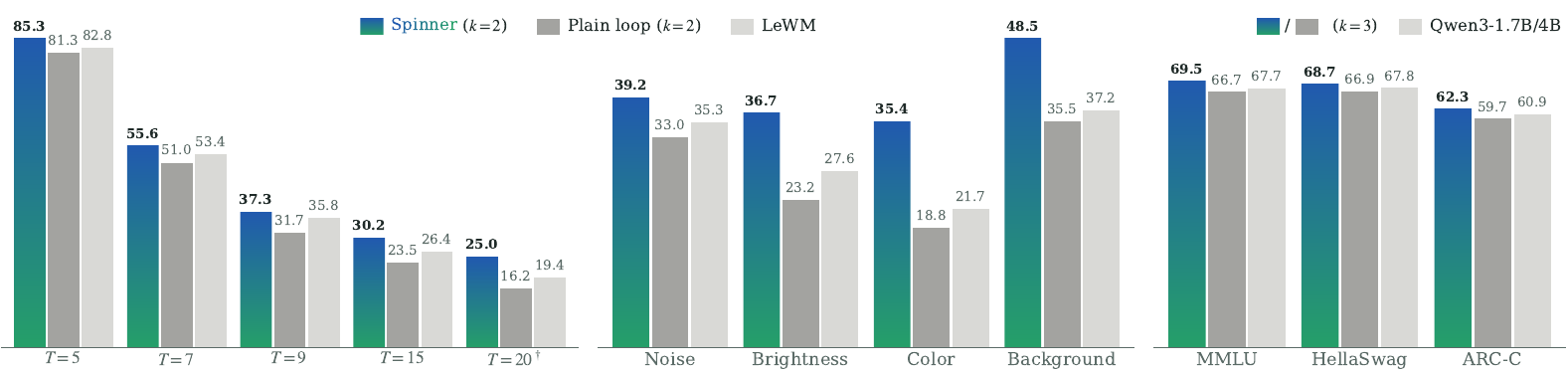}
\caption{Planning success (\%) averaged across OGB-Cube, Push-T, and TwoRoom at planning horizon $T$ (left); task-averaged success under visual shifts across the three tasks ($T$=5, middle); and log-likelihood-scored benchmark accuracy (\%) averaged across Qwen3-1.7B and 4B (right). World-model variants use two loops by default, while language-model variants use three (see \cref{sec:exp_main} for more results).}
\label{fig:intro_summary}
\vspace{-0.3cm}
\end{figure*}

We first instantiate \method in LeWM~\cite{lewm2026}, where a looped predictor models physical dynamics for action planning. Using ground-truth object and agent states, we analyze slot representations, pointer attention, and gate behavior across physical regimes (\cref{sec:exp_ablation,sec:supp_vis}). On OGBench-Cube~\cite{park2025ogbench}, TwoRoom~\cite{sobal2025stress}, and Push-T~\cite{zhou2024dinowm}, \method improves success rate over LeWM and plain looping across different planning horizons (dynamics generalization) and under out-of-distribution (OOD) visual shifts in noise, brightness, object color, and background (\cref{fig:intro_summary}, left and middle). We also test large language models (LLMs) with frozen Qwen3-1.7B/4B~\cite{qwen3technicalreport} backbones, training only the added memory and control modules on 100M FineWeb-Edu tokens~\cite{lozhkov2024finewebedu} (1\% of 10B total). \method improves both model scales on MMLU~\cite{hendrycks2021mmlu}, HellaSwag~\cite{zellers2019hellaswag}, and ARC-C~\cite{clark2018arc}, while plain looping reduces accuracy (\cref{fig:intro_summary}, right).

In summary, our contributions are threefold: (1) We find that plain looping causes residual-state explosion on manipulation tasks and lowers planning success, which shows that a looped Transformer needs a controller to regulate its information flow rather than simply more recursive depth; (2) We ask what information the controller should use and how to select it. Inspired by the Turing machine with the separate memory, pointers, and control, we propose \method and instantiate this new configuration in both world models and language models; (3) \method improves planning success over LeWM and plain looping on 3 control tasks, generalizes to longer horizons, and is more robust to visual shifts.

\section{Related Work}
\label{sec:related}

\noindent\textbf{Looped Transformers.}
Adaptive computation varies the amount of processing per input through learned halting or token routing~\cite{graves2016act,dehghani2019universal,banino2021pondernet,raposo2024mod}.
Looped Transformers instead reuse the same layers to increase effective depth without adding parameters, which has been explored for programmable computation~\cite{giannou2023looped}, latent reasoning in language models~\cite{geiping2025recurrent,zhu2025ouro,wang2026smelt}, and diffusion Transformers~\cite{chng2026loopeddit}.
Attention Residuals replaces fixed residual accumulation with a learned aggregation of earlier layer outputs~\cite{chen2026attnres}, while Parcae models looping as a dynamical system over the residual stream and stabilizes it by parameterizing the state-transition matrix as a negative diagonal matrix~\cite{prairie2026parcae}.
\method introduces a new computational configuration for looped Transformers: memories, pointers, and a controller. Memory preserves historical information; controller uses memory and hidden states to generate gates that regulate information flow across loops, addressing residual-state explosion in recursive computation. 

\noindent\textbf{Memory in Neural Networks.}
Neural Turing Machines and Differentiable Neural Computers separate neural computation from addressable storage, using learned read and write operations to maintain information over time~\cite{graves2014ntm,graves2016dnc}.
Recurrent Memory Transformer~\cite{bulatov2022rmt} passes memory tokens between text segments; MEMORYLLM~\cite{wang2024memoryllm} updates a fixed-size latent pool; and Titans~\cite{behrouz2025titans} uses a neural module to retain earlier context.
In visual reasoning, ViLoMem~\cite{bo2026vilomem} and WorldMM~\cite{yeo2026worldmm} organize prior multimodal experience into memories for subsequent retrieval. For such external memories, performance depends on retrieving relevant content and the language model's ability to use it in context.
In \method, pointers decide which part of the input each memory slot reads, and a GRU updates a fixed number of learnable slots, so the memory does not grow with additional episodes. The memory then directly controls the model's computation, without expanding its input tokens.

\noindent\textbf{World models.}
World models learn dynamics to support imagined rollouts and control. Reward-driven methods such as DreamerV3~\cite{hafner2023dreamerv3} and TD-MPC2~\cite{hansen2024tdmpc2} use latent predictions for policy learning and action planning. For reward-free, image-goal planning, action-conditioned joint-embedding models predict future visual representations and optimize actions in the learned space. DINO-WM~\cite{zhou2024dinowm} and V-JEPA-2~\cite{assran2025vjepa2} learn dynamics over pretrained visual features, whereas PLDM~\cite{sobal2025pldm} and LeWM~\cite{lewm2026} train visual representations and dynamics jointly from pixels. H-JEPA~\cite{zhang2026hjepa} predicts dynamics at multiple temporal scales, physically grounded JEPA~\cite{liu2026groundedjepa} introduces objectives to preserve action-sensitive information, and LRC-JEPA~\cite{huang2026lrcjepa} separates predictive dynamics from residual visual context.
However, complex physical dynamics are difficult to capture in a single forward pass, and they depend not only on the current observation but also on past observations. A world model therefore needs both iterative computation and a memory of what it has actually observed.
\section{Method}
\label{sec:method}

\subsection{Preliminaries and Problem Setup}
\label{sec:loopproblem}

\noindent\textbf{Looped Transformers.}
Looped Transformers increase effective depth by repeatedly applying shared layers without increasing the parameter count. Recent studies~\cite{wang2026smelt,prairie2026parcae} show that repeating the middle layers provides an effective trade-off between computation and performance. Following this design, we select the middle half of the Transformer layers as the recurrent block.

Let $\mathcal{P}$ be the prelude before this block, $\mathcal{R}=B_a\circ\cdots\circ B_b$ the recurrent block, and $\mathcal{C}$ the coda after it. For $K$ passes, the forward computation is $\vect{h}^{(0)}=\mathcal{P}(\vect{x})$, $\vect{h}^{(k)}=\mathcal{R}(\vect{h}^{(k-1)})$ for $k=1,\ldots,K$, and $\vect{y}=\mathcal{C}(\vect{h}^{(K)})$.
The same layers $B_a,\ldots,B_b$ are used at every pass; thus the model executes: \[
\underbrace{L-(b-a+1)}_{\text{Prelude + coda}}
+
\underbrace{K(b-a+1)}_{\text{Recurrent block}}
=
L+(K-1)(b-a+1)
\] layers while storing only $L$ sets of layer weights. Each layer uses a residual update $B_\ell(\vect{h})=\vect{h}+\Delta_\ell(\vect{h})$. Writing $F_{\mathcal{R}}(\vect{h})=\mathcal{R}(\vect{h})-\vect{h}$ for one recurrent block pass (comprising $b-a+1$ Transformer layers) gives:
\begin{equation}
  \begin{aligned}
    \vect{h}^{(k)} &= \vect{h}^{(k-1)} + F_{\mathcal{R}}\big(\vect{h}^{(k-1)}\big)\\
    &= \vect{h}^{(0)} + \sum_{m=1}^{k} F_{\mathcal{R}}\big(\vect{h}^{(m-1)}\big).
  \end{aligned}
  \label{eq:plainloop}
\end{equation}

Each block update accumulates in the same residual stream (all weights are the same across loops), potentially amplifying the hidden-state magnitude across loops.
To see how this can affect the statistic in \cref{fig:intro_state}, treat the full hidden sequence as a vector and consider a fixed point $\vect{h}_*$ of $\mathcal{R}$. Let $\delta\vect{h}^{(k)}=\vect{h}^{(k)}-\vect{h}_*$ and $J=\nabla F_{\mathcal{R}}(\vect{h}_*)$. Under a local linear approximation, it evolves as:
\begin{equation}
  \delta\vect{h}^{(K)}\approx (I+J)^K\delta\vect{h}^{(0)}.
  \label{eq:residual_explosion}
\end{equation}
If $I+J$ has an eigenvalue with magnitude greater than one, a perturbation along that direction can grow exponentially and come to dominate the hidden state (the more loops, the larger the growth).  This provides a possible explanation for residual-state explosion under repeated computation.

\noindent\textbf{Problem Setup.} 
We consider both \emph{2D/3D manipulation} and \emph{multiple-choice language understanding} tasks:
(1) Given a current image $o_t$ and a goal image $o_g$, the agent must choose actions that bring the environment to the goal. Specifically, 2D Push-T requires pushing a T-shaped block into a target pose~\cite{zhou2024dinowm}; 2D TwoRoom requires navigating through a door to a target in the other room~\cite{sobal2025stress}; and 3D OGBench-Cube requires a robot arm to pick up and place a cube~\cite{park2025ogbench}.
Following LeWM, we use the Cross-Entropy Method (CEM)~\cite{rubinstein1999cem} to optimize action sequences over $T$ prediction steps. Each candidate is rolled out by the predictor and scored by its terminal distance $\|\hat z_{t+T}-z_g\|_2^2$, where $z_g=enc_\theta(o_g)$ is the encoded real goal image; (2) Given a prompt and candidate continuations, the model selects an answer by comparing their log likelihoods. Specifically, each input consists of a question or context, optionally with few-shot examples, followed by a set of candidate continuations. For each candidate, the model computes its conditional log likelihood by summing the log probabilities of its tokens. The answer with the highest score is selected, without free-form generation.

\begin{figure}[t]
  \centering
  \includegraphics[width=\linewidth]{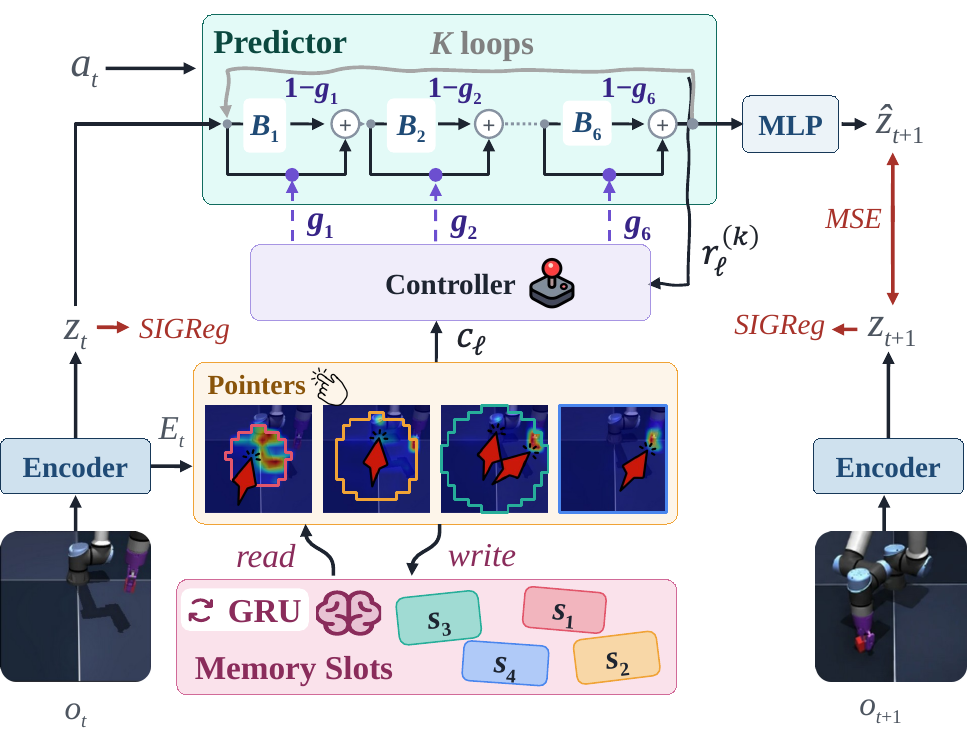}
  \caption{\textbf{\method in LeWM.} The pointers assign slots to the visual region and guide what they read from the patch tokens $\Hpatch_t$; the read information is then written into the memory via GRU updates.  The controller uses the memory and the predictor state ($\vect{c}_\ell$/$\vect{r}_\ell^{(k)}$ in \cref{eq:gate}) to generate layer-wise gates $\vect{g}_\ell$ that regulate the looped predictor. For simplicity, the loop is drawn over all layers; in practice only the middle layers are looped (\cref{alg:middleloop}).}
  \label{fig:overview}
  \vspace{-0.3cm}
\end{figure}

\begin{figure}[t]
  \centering
  \includegraphics[width=0.6\linewidth]{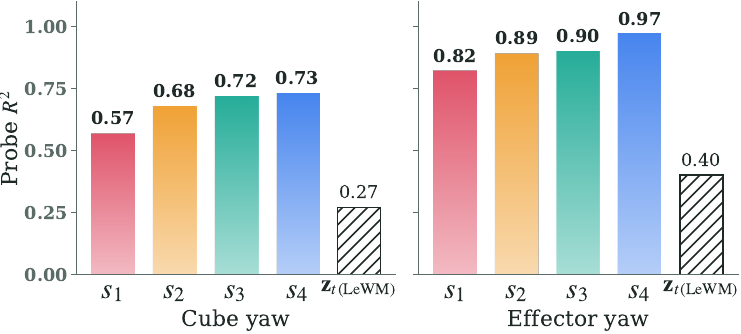}\hfill
  \includegraphics[width=0.373\linewidth]{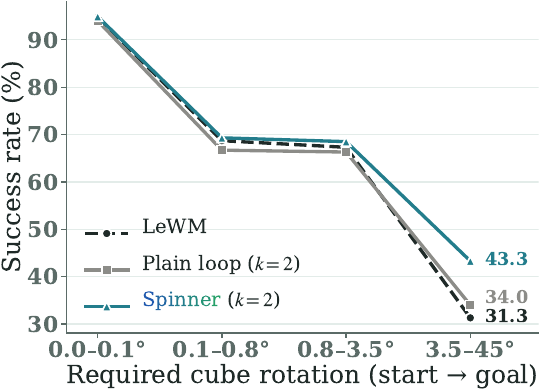}
  \caption{Probe $R^2$ for cube yaw and end-effector yaw from each memory slot and from the LeWM embedding $\mathbf{z}_t$ (left). Planning success by the cube rotation required from start to goal (right).}
  \label{fig:memory_probe}
\vspace{-0.3cm}
\end{figure}

\subsection{Light the Corners: \method}
\label{sec:spinner}
\noindent\textbf{Overview.} (1) \emph{LeWM} (\cref{fig:overview}).
At time $t$ the model receives an image observation $o_t$.
A ViT encoder maps $o_t$ to $N$ patch tokens and one class token, and a projector maps the class token to the frame embedding:
\begin{equation}
  (\Hpatch_t,\ \mathbf{z}_t)=\mathrm{enc}_\theta(o_t),\qquad
  \Hpatch_t\in\mathbb{R}^{N\times D},\quad \mathbf{z}_t\in\mathbb{R}^{1\times D}.
  \label{eq:encoder}
\end{equation}
The two outputs play different roles.
The patch tokens $\Hpatch_t$ preserve spatial information through patch-level representations, while $\mathbf{z}_t$ provides a global representation of the frame. The baseline uses only $\mathbf{z}_t$, discarding the patch tokens $\Hpatch_t$. An action encoder maps each action $a_t$ to an embedding $\mathbf{a}_t$.
The predictor $f_\theta$ is a causal Transformer with $L$ layers.
It takes the previous $n$ frame embeddings as history ($n$=3 by default), incorporates action embeddings at each layer through AdaLN-Zero~\cite{peebles2023dit}, and predicts the next frame:
\begin{equation}
   \mathbf{\hat z}_{t+1}=f_\theta\big(\mathbf{z}_{t-n+1:t},\ \mathbf{a}_{t-n+1:t}\big).
  \label{eq:predictor}
\end{equation}
The predictor input is the sequence $\mathbf{z}_{t-n+1:t}\in\mathbb{R}^{3\times D}$, which are projected into hidden states $\vect{h}\in\mathbb{R}^{3\times D}$ (one vector per time step). During inference planning, the predictor operates autoregressively, appending each predicted embedding to context to predict next state conditioned on subsequent actions. Only the initial frame is observed; all subsequent embeddings are predicted.

(2) \emph{Where \method enters} (\cref{fig:overview}). (i) \textbf{Memory from observations}: We construct the memory from visual observations, because the world model learns physical dynamics from observed scenes. The memory should be condensed from the complete observation frame, whose spatial details are important for understanding physical interactions. We therefore let the memory slots read the patch tokens $\Hpatch_t$ of the observed frame through cross-attention, guided by the pointers.
(ii) \textbf{Pointer between slots and patches}: Like Turing-machine pointers, which determine where memory is accessed, our pointers guide each slot toward relevant visual regions and decide what the memory read from the new observations. For example, attention masks restrict each slot to a specific region, while learned cross-attention selects finer-grained information from the 
patches within that region. A GRU then determines what each slot retains or overwrites. (iii) \textbf{Controller in the looped predictor.} Since the predictor learns physical dynamics, we apply looping to its middle Transformer layers $B_a,\ldots,B_b$, forming a recurrent block $\mathcal{R}$ repeated for $K$ loops. A controller reads memory and the current predictor state to generate layer-wise gates that regulate residual updates, so that the memory steers the information flow across loops. Importantly, the memory slots are not added to the predictor's token sequence, which still contains only three frames. The full procedure is given in \cref{alg:middleloop}, and the implementation details for language models are provided in \cref{sec:supp_impl}.

\subsubsection{Memory and its update}
Our parametric memory $\Smem=(\vect{s}_1,\ldots,\vect{s}_{N_s})\in\mathbb{R}^{N_s\times D}$ consists of $N_s$ learnable slots.
They capture the physical state of the scene more accurately than the frame embedding $\mathbf{z}_t$, in particular the orientation of objects. \cref{fig:memory_probe} shows this on OGB-Cube: a non-linear probe recovers cube yaw and end-effector yaw from every slot more accurately than from $\mathbf{z}_t$ of the same frame, with the coefficient of determination $R^2$ rising from $0.27$ to $0.57$--$0.73$ for cube yaw and from $0.40$ to $0.82$--$0.97$ for effector yaw.
Planning also becomes harder as the required cube rotation increases. For the largest rotation range, \method improves planning success by 12.0\%.

For the update, let $\vect{u}_i\in\mathbb{R}^{1\times D}$ denote the information read by slot $s_i$ from the patch tokens through the pointer (\cref{eq:masked}). A GRU~\cite{cho2014gru} selectively integrates the retrieved information into each memory slot. Omitting bias terms, the update equations are as follows:
\begin{equation}
  \begin{aligned}
    \boldsymbol{\eta}_i &= \sigma\big(W_\eta\vect{u}_i+U_\eta\vect{s}_i\big),\quad
    \boldsymbol{\alpha}_i = \sigma\big(W_\alpha\vect{u}_i+U_\alpha\vect{s}_i\big),\\
    \hat{\vect{s}}_i &= \tanh\!\big(W_s\vect{u}_i+\boldsymbol{\eta}_i\odot U_s\vect{s}_i\big),\\
    \vect{s}_i &\leftarrow \boldsymbol{\alpha}_i\odot\vect{s}_i+(\vect{1}-\boldsymbol{\alpha}_i)\odot\hat{\vect{s}}_i,\\
    \vect{s}_i &\leftarrow \vect{s}_i+\mathrm{FFN}(\vect{s}_i).
  \end{aligned}
  \label{eq:gru}
\end{equation}
The update gate $\boldsymbol{\alpha}_i$ determines how much of the existing slot representation is retained versus replaced by the candidate $\hat{\vect{s}}_i$ computed from the read information. The GRU and FFN weights are shared across slots.

\begin{algorithm}[t]
\caption{\method{} looped predictor in LeWM. Layers $a,\ldots,b$ are repeated $K$ times.}
\label{alg:middleloop}
\small
\begin{algorithmic}[1]
\REQUIRE Frame embeddings $\mathbf{z}_{t-n+1:t}$, patch tokens $\Hpatch$, memory $\Smem$, mask $\Mmask$
\STATE \textcolor{memorycolor}{$\Smem\leftarrow\operatorname{Write}\big(\Smem,\operatorname{Read}(\Smem,\Hpatch;\Mmask)\big)$}
    \hfill $\triangleright$ \textcolor{memorycolor}{memory/pointer}, \cref{eq:masked,eq:gru}
\STATE \textcolor{controlcolor}{$\vect{g}^{(0)}\leftarrow\operatorname{Controller}(\Smem,\mathbf{z}_{t-n+1:t})$}
    \hfill $\triangleright$ \textcolor{controlcolor}{gates from the input}, \cref{eq:gate}
\STATE $\vect{h}^{(0)}\leftarrow\operatorname{Layers}_{1:a-1}\big(\mathbf{z}_{t-n+1:t};\vect{g}^{(0)}\big)$
    \hfill $\triangleright$ prelude
\FOR{$k=1,\ldots,K$}
    \STATE 
    \textcolor{controlcolor}{$\vect{g}^{(k)}\leftarrow\operatorname{Controller}(\Smem,\vect{h}^{(k-1)})$}
    \hfill $\triangleright$ \textcolor{controlcolor}{gates from the looped state}, \cref{eq:gate}
    \STATE $\vect{h}^{(k)}\leftarrow\operatorname{Layers}_{a:b}
    \big(\vect{h}^{(k-1)};\vect{g}^{(k)}\big)$
    \hfill $\triangleright$ looped block
\ENDFOR
\STATE \textbf{return} $\operatorname{Layers}_{b+1:L}
\big(\vect{h}^{(K)};\vect{g}^{(0)}\big)$
    \hfill $\triangleright$ coda
\end{algorithmic}
\end{algorithm}

\begin{figure*}[t]
\centering
\includegraphics[width=0.95\textwidth]{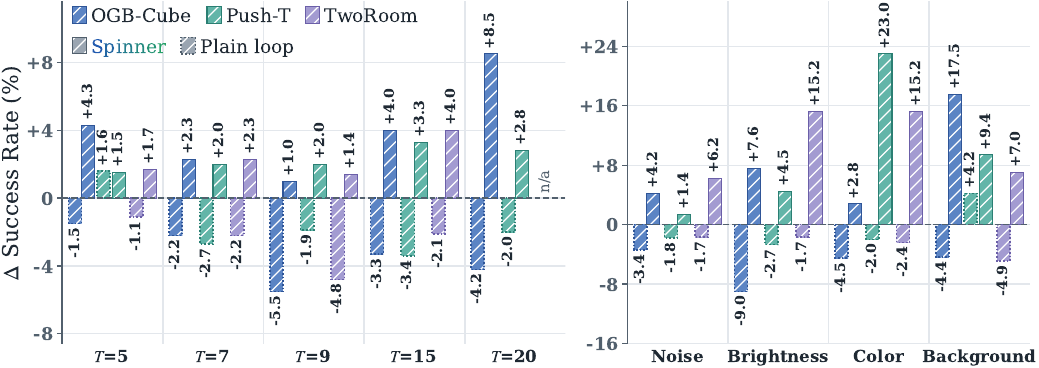}
\caption{Planning success rate gains or drops \vs LeWM for \method (solid outline) and plain looping (dotted outline), both with $K$=2. Longer planning horizons $T$, with the goal $5T$ environment steps ahead (left panel), where TwoRoom episodes are too short for a 20-step horizon, so $T$=20 is not evaluated on this task (n/a). The visual shifts applied at test time without retraining (right panel).}
\vspace{-1ex}
\label{fig:exp_delta}
\end{figure*}

\subsubsection{Pointer}
The pointer computes the read $\vect{u}_i$ through masked cross-attention from slot $\vect{s}_i$ to the visual patch tokens. The mask is important for preventing slot collapse: without this restriction, different slots may attend to the same visual information and learn nearly identical representations, rather than capturing distinct objects or physical dynamics (without the mask, the slots have a mean pairwise cosine similarity of 0.97–0.99; see \cref{fig:exp_slot_pca}). To encourage diversity, we introduce a binary mask $\Mmask\in\{0,1\}^{N_s\times N}$, where $M_{ij}=1$ indicates that slot $i$ can attend to patch $j$. The masked cross-attention is defined as:
\begin{equation}
  \vect{u}_i =
  \operatorname{CrossAttn}\left(
    \vect{s}_i,\mathbf{E},\mathbf{E};\Mmask_i
  \right),
  \label{eq:masked}
\end{equation}
where $\operatorname{CrossAttn}(Q,K,V;M)$ denotes scaled dot-product cross-attention with mask $M$, $\mathbf{E}\in\mathbb{R}^{N\times D}$ denotes the visual patch tokens, and $\Mmask_i$ is the mask for slot $\vect{s}_i$.

The simple nested mask assigns progressively larger spatial regions to different slots: $M_{ij}=\mathbbm{1}[\pi(j)\le \lfloor iN/N_s\rfloor]$, where $\pi(j)$ denotes the rank of patch $j$ ordered by its distance from the image centre.
The first slot attends to a small central region, and each subsequent slot covers a larger region containing the previous one, with the last slot attending to the entire image. Unlike disjoint partitioning, the nested mask provides different spatial views while preserving global coverage. The mask is fixed, introducing no additional parameters or auxiliary loss, while the learned cross-attention weights adaptively select fine-grained information within each slot's assigned region according to the task. 

\subsubsection{Controller}
The controller regulates information flow through the predictor by generating a channel-wise gate for each layer. Unlike standard residual connections that continuously accumulate updates, the controller selectively preserves existing representations or incorporates new information based on the memory and current predictor state.

Specifically, the controller combines two sources of information: (i) a memory representation $\underline{\vect{c}_\ell}$, obtained by attending to the memory slots $\Smem$ with a learned layer-specific query $\boldsymbol{\lambda}_\ell$, \ie, $\vect{c}_\ell=\operatorname{CrossAttn}(\boldsymbol{\lambda}_\ell,\Smem,\Smem)$, unmasked attention without $\textbf{M}$, and (ii) a state representation $\underline{\vect{r}_\ell^{(k)}}$, obtained through cross-attention using another learned layer-specific query $\boldsymbol{\lambda}'_\ell$, with the current predictor state  $\vect{h}_t^{(k)}$ and its temporal changes $\vect{v}_t^{(k)}=\vect{h}_t^{(k)}-\vect{h}_{t-1}^{(k)}$ concatenated as the keys and values. The gates are generated by:
\begin{equation}
  \vect{g}_\ell^{(k)}
  = \sigma\left(W_o\left(\underline{\vect{c}_\ell+\vect{r}_\ell^{(k)}}\right)+b_{\mathrm g}\right),
  \label{eq:gate}
\end{equation}
where $\sigma$ is the sigmoid function, $W_o$ and $b_{\mathrm g}$ are the weights and bias of output projection. The memory term provides observation-dependent information, while the state term allows the gate to adapt as the predictor evolves across loops.

(1) \noindent\emph{Highway update.}
We replace the standard residual addition with a gated highway update:
\begin{equation}
  \vect{h}\leftarrow
  \vect{g}_\ell^{(k)}\odot\vect{h}
  +\left(\vect{1}-\vect{g}_\ell^{(k)}\right)
  \odot\Delta_\ell(\vect{h}),
  \label{eq:highway}
\end{equation}
where $\Delta_\ell(\vect{h})$ denotes the layer's transformed representation before residual addition. The gate determines how much of the previous representation is preserved versus replaced by the new update. This formulation directly controls the contribution of the previous state, mitigating uncontrolled accumulation across repeated layers. The controller uses layer-specific learned queries, while the attention modules and gate projection are shared across layers. Gates are computed from the predictor state before each pass, allowing the same weight-tied layers to adapt their information flow across loops.  (2) \noindent\emph{Initialization.} We initialize the gate bias $b_{\mathrm g}=5$ and $W_o$ with small random weights, so the gates initially approach $\sigma(5)\approx0.993$, keeping each gated layer close to the identity. This prevents excessive shrinking of hidden states during early training. We also initialize the output projection of the state-attention module to zero, so the controller initially generates gates using only memory information $\vect{c}_\ell$ and gradually learns to incorporate the predictor state $\vect{r}_\ell^{(k)}$ during training.

\noindent\textbf{Training objective.}
\method adds no loss term.
The memory, pointer, and controller are trained end to end with the encoder and predictor under the LeWM objective.
The loss is applied only to the output of the final loop, without intermediate supervision. The total loss is defined as follows:
\begin{equation}
  \mathcal{L}\triangleq
  \underbrace{\big\lVert f_\theta\big(\mathbf{z}_{t-n+1:t},\,\mathbf{a}_{t-n+1:t})-\mathbf{z}_{t+1}\big\rVert_2^2}_{\mathcal{L}_{\mathrm{pred}}}
  +\beta\,\mathrm{SIGReg}(\mathbf{Z}).
  \label{eq:total}
\end{equation}
The prediction loss $\mathcal{L}_{\mathrm{pred}}$ supervises the predicted next-frame embedding against its encoded target. Gradients propagate through the predictor, recurrent loops, memory, and control gates to the vision encoder, allowing these components to be optimized jointly.
SIGReg~\cite{balestriero2025lejepa} is computed on $\mathbf{Z}$, which stacks the embeddings $\mathbf{z}_t$ of all frames in the batch; it keeps their distribution close to an isotropic Gaussian to prevent representation collapse, with weight $\beta$=0.1.

\section{Experiments }
\label{sec:exp}

\subsection{Experimental Setup}
\label{sec:exp_setup}

\noindent\textbf{Training.}
\emph{(1) World model.} Following LeWM~\cite{lewm2026}, each model is trained offline on pre-collected trajectories of Push-T, TwoRoom, and OGB-Cube, using clips of $n$=3 history frames and one target frame. All variants share the LeWM encoder and 6-layer predictor; \method loops predictor layers 3--5 for $K$=2 passes with $N_s$=4 slots by default. We train for 10 epochs using AdamW with a learning rate of $5\times10^{-5}$ and a batch size of 128. Baselines trained under the same settings include (i) LeWM, the original single-pass predictor, (ii) a plain loop, which repeats the same layers without memory, pointer, or controller, and (iii) a deeper predictor (6$\times K$) with $K$ times as many untied layers, which separates the benefit of looping from that of additional parameters.
\emph{(2) Language model.} We freeze Qwen3~\cite{qwen3technicalreport} at two scales (1.7B and 4B) and train only the added memory and control modules (about 67.5M and 95.1M parameters), with a window of six middle layers looped for $K$=2/3 loops. The memory uses $N_s$=64 slots for 1.7B and $N_s$=128 for 4B. Training uses the next-token cross-entropy on 100M tokens of FineWeb-Edu~\cite{lozhkov2024finewebedu} (about 1\% of the 10B-token sample), with AdamW, a peak learning rate of $10^{-4}$, and 65{,}536 tokens per step for 1{,}526 steps.

\noindent\textbf{Evaluation.}
\emph{(1) World model.} We plan with CEM~\cite{rubinstein1999cem} over a horizon of $T$=5 model steps towards a goal image 25 environment steps ahead, and report the success rate over 200 episodes for each of 3 seeds~\cite{lewm2026}; all models see the same episodes and planner noise. Without retraining, we further test longer horizons ($T$ up to 20) and visual shifts in noise, brightness, object colour, and background.
\emph{(2) Language model.} We evaluate MMLU~\cite{hendrycks2021mmlu} (5-shot), HellaSwag~\cite{zellers2019hellaswag} (0-shot), and ARC-C~\cite{clark2018arc} (25-shot), scoring each candidate answer by its log likelihood, and compare against the frozen backbone and its plain looped counterpart. More training and evaluation details are provided in \cref{sec:supp_wm_setup,sec:supp_llm}.

\subsection{Main Results}
\label{sec:exp_main}

\noindent\textbf{Manipulation with world models.}
We first evaluate \method{} under the standard LeWM setting ($T$=5, no visual perturbations). \method{} improves performance by 1.5--4.3\% across all three tasks, while plain looping underperforms LeWM (\cref{fig:exp_delta}). We further introduce two evaluation settings, both without retraining, to examine how well \method generalizes to more complex dynamics and how robust it is to visual perturbations.
(1) \emph{Longer horizons.} A longer horizon is where a world model is tested the hardest, since the prediction error of each step compounds along the rollout. \method improves over LeWM on every task at every horizon, and the improvement widens as the goal moves further away: averaged over tasks, it rises from +2.5 points at $T$=5 to +3.8 at $T$=15, and reaches +8.5 on OGB-Cube at $T$=20.  In contrast, plain looping underperforms LeWM in all 14 settings, by up to 5.5 points, although it repeats exactly the same layers for the same number of loops.
(2) \emph{Visual shifts.} Without retraining, \method{} outperforms LeWM under four visual shifts across three tasks, with average gains of +3.9 (noise), +9.1 (brightness), +13.7 (color), and +11.3 (background) points. In contrast, plain looping underperforms LeWM in 11 of 12 cases.  Notably, the gain is the largest where LeWM degrades the most: under the color shift on Push-T, LeWM drops to 3.0\%, while \method retains 26.0\%. We attribute this robustness to memory/pointers: unlike a global frame embedding that compresses all signals into one vector, memories preserve distinct information and can be selectively updated in parallel (\cref{fig:exp_slot_pca}).

\begin{table}[t]
\centering
\caption{Accuracy (\%) on 3 knowledge-answering benchmarks. Values in parentheses show the change of \method \vs backbone.}
\label{tab:exp_llm}
\vspace{-1ex}
\begingroup
\renewcommand{\arraystretch}{1.08}
\arrayrulecolor{black}
\resizebox{\columnwidth}{!}{%
\begin{tabular}{llccl}
\toprule
\textbf{Model} & \textbf{Benchmark} & \textbf{Base} & \textbf{Plain loop} & \textbf{\method} \\
\midrule

\rowcolor{tableshade}
\multicolumn{5}{l}{\textbf{\textit{$K$=2 loops}}} \\
\multirow{3}{*}{Qwen3-1.7B}
& MMLU      & 62.63 & 62.03~\drop{-0.60} & \textbf{63.55}~\gain{+0.92} \\
& HellaSwag & 66.48 & 66.07~\drop{-0.41} & \textbf{66.79}~\gain{+0.31} \\
& ARC-C     & 55.38 & 54.29~\drop{-1.09} & \textbf{56.43}~\gain{+1.05} \\
\midrule
\multirow{3}{*}{Qwen3-4B}
& MMLU      & 72.67 & 72.01~\drop{-0.66} & \textbf{74.77}~\gain{+2.10} \\
& HellaSwag & 69.09 & 68.32~\drop{-0.77} & \textbf{69.92}~\gain{+0.83} \\
& ARC-C     & 66.47 & 65.73~\drop{-0.74} & \textbf{67.19}~\gain{+0.72} \\
\midrule

\rowcolor{tableshade}
\multicolumn{5}{l}{\textbf{\textit{$K$=3 loops}}} \\
\multirow{3}{*}{Qwen3-1.7B}
& MMLU      & 62.63 & 61.65~\drop{-0.98} & \textbf{64.21}~\gain{+1.58} \\
& HellaSwag & 66.48 & 65.71~\drop{-0.77} & \textbf{67.15}~\gain{+0.67} \\
& ARC-C     & 55.38 & 53.24~\drop{-2.14} & \textbf{56.83}~\gain{+1.45} \\
\midrule
\multirow{3}{*}{Qwen3-4B}
& MMLU      & 72.67 & 71.76~\drop{-0.91} & \textbf{74.82}~\gain{+2.15} \\
& HellaSwag & 69.09 & 68.10~\drop{-0.99} & \textbf{70.30}~\gain{+1.21} \\
& ARC-C     & 66.47 & 66.13~\drop{-0.34} & \textbf{67.82}~\gain{+1.35} \\
\bottomrule
\end{tabular}%
}
\endgroup
\vspace{-0.1cm}
\end{table}

\noindent\textbf{Knowledge answering with language models.}
We further extend \method{} to the Qwen3 backbone and evaluate it on three knowledge benchmarks (\cref{tab:exp_llm}). The plain loop reduces accuracy on every benchmark at both scales, by 0.71\% on average with $K$=2 and 1.02\% with $K$=3, since the LLMs were never trained to be repeated. \method reverses this drop in all 12 cases, gaining $\sim$1.0\% on average with $K$=2 and 1.4\% with $K$=3 (up to +2.15 on MMLU with Qwen3-4B), while training fewer than 100M added parameters and still leaving the backbone untouched. This benefit does not grow without limit; however, in our experiments, $K$=4 brings no clear gain over $K$=3, and accuracy starts to decline at $K$=5, so we use $K$=3 at most.

\begin{discussionbox}
\noindent\textbf{Takeaway: configuration, not computation, makes looping work.}
Across a world model and a language model, repeating layers without memory, pointer and control falls below the unlooped model in nearly every setting, whereas \method improves over it in all of them. Moreover, \method is more robust to shifts in dynamics and in visual conditions, with larger gains at the longest horizons. This suggests that what a looped Transformer lacks is not depth but a memory to carry across loops, a pointer to read into it, and a controller to decide how each loop uses it.
\end{discussionbox}
\vspace{-1ex}

\subsection{Ablation Study}
\label{sec:exp_ablation}

\noindent\textbf{Loops, layers, and slots.}
(1) \emph{Loops} (\cref{tab:exp_loops}). Plain loop degrades as $K$ grows and falls below LeWM at $K$=8 on all three tasks, whereas \method peaks at $K$=2/4. It already improves over LeWM at $K$=1, where no layer is repeated, showing that three components are useful by themselves; looping then adds further, mostly on OGB-Cube (+2.7\%) (2) \emph{Layers} (\cref{tab:exp_depth}). The gain does not come from more layers: a predictor with twice as many untied layers (28.8M parameters, against 19.0M for \method) improves only on Push-T and stays below \method on all three tasks, and one with four times as many falls below the base on all of them.
(3) \emph{Slots} (\cref{tab:exp_slots}). One slot cannot keep different scene content apart and falls below LeWM on OGB-Cube/Push-T; SR peaks at $N_s$=4/6, whereas LLMs use more (64/128).

\providecommand{\best}[1]{\cellcolor{tableshade}\textbf{#1}}
\begin{table}[t]
\centering
\caption{Effect of the number of loops $K$ on planning success rate (\%). The best $K$ of each row is shaded.}
\label{tab:exp_loops}
\vspace{-1ex}
\begingroup
\renewcommand{\arraystretch}{1.08}
\arrayrulecolor{black}
\resizebox{\columnwidth}{!}{%
\begin{tabular}{llccccc}
\toprule
\textbf{Task} & \textbf{Model} & $K$=\textbf{1} & \textbf{2} & \textbf{4} & \textbf{6} & \textbf{8} \\
\midrule
\multirow{2}{*}{OGB-Cube}
& Plain loop & \best{70.5} & 69.0 & 68.2 & 68.7 & 67.2 \\
& \method & 72.1 & 74.8 & \best{75.0} & 74.3 & 74.5 \\
\midrule
\multirow{2}{*}{Push-T}
& Plain loop & 91.7 & \best{93.3} & 92.8 & 91.4 & 89.7 \\
& \method & 92.8 & \best{93.2} & 92.1 & 93.0 & 91.0 \\
\midrule
\multirow{2}{*}{TwoRoom}
& Plain loop & \best{86.2} & 85.1 & 84.3 & 83.1 & 84.0 \\
& \method & 88.3 & \best{88.6} & 87.3 & 86.5 & 87.9  \\
\bottomrule
\end{tabular}%
}
\endgroup
\end{table}

\begin{table}[t]
\centering
\caption{Planning success rate (\%) with a deeper predictor of untied layers. Values in parentheses show the change \vs the 6-layer base predictor.}
\label{tab:exp_depth}
\begingroup
\renewcommand{\arraystretch}{1.08}
\arrayrulecolor{black}
 \small  
\resizebox{\columnwidth}{!}{%
\begin{tabular}{lclll}
\toprule
\textbf{Predictor} & \textbf{Layers} & \textbf{OGB-Cube} & \textbf{Push-T} & \textbf{TwoRoom} \\
\midrule
Base (1$\times$)   & 6  & \textbf{70.5} & 91.7 & \textbf{86.2} \\
\midrule
Deeper (2$\times$) & 12 & 69.3~\drop{-1.2} & \textbf{92.3}~\gain{+0.6} & 84.9~\drop{-1.3} \\
Deeper (4$\times$) & 24 & 67.0~\drop{-3.5} & 91.2~\drop{-0.5} & 84.8~\drop{-1.4} \\
\bottomrule
\end{tabular}%
}
\endgroup
\end{table}

\begin{table}[t]
\centering
\caption{Effect of the number of slots $N_s$ on planning success rate (\%), with $K$=2 loops. The best $N_s$ of each task is shaded.}
\label{tab:exp_slots}
\begingroup
\renewcommand{\arraystretch}{1.08}
\arrayrulecolor{black}
 \small    
\setlength{\tabcolsep}{10pt}
\begin{tabular}{lccccc}
\toprule
\textbf{Task} &$N_s$=\textbf{1} & \textbf{2} & \textbf{4} & \textbf{6} & \textbf{8} \\
\midrule
OGB-Cube & 68.3 & 73.5 & 74.8 & \best{75.3} & 72.8 \\
Push-T & 90.8 & 91.8 & \best{93.2} & 91.0 & 93.0 \\
TwoRoom & 86.8 & 88.0 & \best{88.6} & 87.1 & 86.8 \\
\bottomrule
\end{tabular}
\endgroup
\end{table}

\begin{figure}[t]
\centering
\includegraphics[width=\columnwidth]{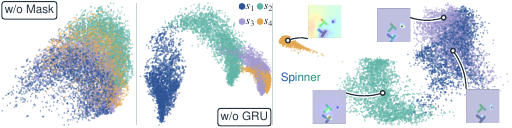}
\caption{PCA of memory slots on Push-T, colored by slot. Without the mask, all four slots collapse into a single cloud. With the mask alone, slots follow the center-out nesting, forming an arc from $s_1$ to $s_4$, with $s_3$ overlapping $s_4$. Adding the GRU groups $s_1$ and $s_3$, which attend to the agent, while $s_4$ captures the background and forms a separate cluster. }
\label{fig:exp_slot_pca}
\end{figure}

\begin{figure}[t]
\centering
\includegraphics[width=\columnwidth]{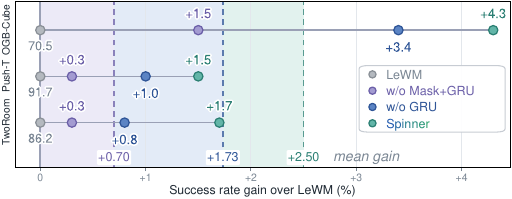}
\vspace{-3ex}
\caption{Component ablation. Each dot is the gain in planning success rate over LeWM, whose success rate is given under the grey dot. Dashed lines mark the mean gain over the three tasks, and each shaded band is the mean gain added by one component.}
\label{fig:exp_ablation}
\vspace{-2ex}
\end{figure}

\begin{figure}[t]
\centering
\includegraphics[width=0.9\columnwidth]{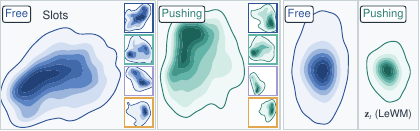}
\caption{KDE of memory slots on Push-T during free motion and pushing (1{,}500 frames each). Large panels show the mean of four slots, while smaller panels show individual slots $s_1$–$s_4$ (top to bottom). Slot distributions vary across regimes, whereas the LeWM embedding $\mathbf{z}_t$ (right) remains compact in both.}
\label{fig:exp_slot_regime}
\vspace{-2ex}
\end{figure}

\noindent\textbf{Effect of each component.}
\method adds memory slots, pointers, and a controller. We first ablate the pointer and the memory together (\cref{fig:exp_ablation}), since the pointer decides which visual regions each slot can read, and the memory writes what is read into the slots. (1) \emph{Center-out nested mask (read).} Comparing the two variants (w/o GRU \vs w/o Mask+GRU), removing the mask lowers average gain from 1.7\% to 0.7\%, and \cref{fig:exp_slot_pca} (left) shows why: all four slots read the same content and cluster together, with a mean pairwise cosine similarity of 0.97, against 0.71 with the mask. (2) \emph{Memory update (write).} Updating the slots with GRU further raises the average gain to +2.5\%. \cref{fig:exp_slot_pca} gives a closer look. With the mask alone, the slots follow its center-out nesting, where $s_1$ covers the central region, $s_2$ a larger one, and $s_4$ the entire image, so that $s_3$ and $s_4$ still largely overlap. With the GRU, the slots become more meaningful, as the model preserves important information while discarding redundancy and distractors: the pointer attention maps show that $s_1$ and $s_3$ both attend to the agent, $s_2$ to the T-shaped object, and $s_4$ mainly to the background.  To see what each slot reads, the insets overlay its pointer attention on a Push-T frame,  where warmer colors indicate higher attention weights (more visualizations in \cref{sec:supp_vis}). 
\vspace{-1ex}
\begin{discussionbox}
\noindent\textbf{Comment: what the memory learns and how it acts both matter.}
A parametric memory does not treat memory as external storage (\eg Markdown files), and it does not add tokens as an episode grows. Instead, it is learned end to end, so that the model learns to condense information into memory and to forget redundancy and distractors. The update mechanism therefore matters, as it directly shapes the quality of slot representations (\crefrange{fig:exp_slot_pca}{fig:exp_slot_regime}); we use a simple GRU, and more advanced update mechanisms are an interesting direction for future work. Finally, memory need not work only through retrieval, with retrieved contents added as a prefix to model's inputs. Here it steers information highways of each layer, and we believe memory can shape the forward computation in more ways.
\end{discussionbox}
\vspace{-1ex}

(3) \emph{Pointing slots across regimes.} As further evidence that pointers can assign slots to distinct content, we sample 1{,}500 Push-T frames per regime (free motion\&pushing) and visualize the kernel density estimate (KDE) distributions of slots and LeWM frame embeddings (\cref{fig:exp_slot_regime}). The slot distributions differ clearly across regimes, whereas LeWM embeddings remain similarly compact. (4) \emph{Controller.} We show that the gates adapt to the regime: swapping the gates generated in different regimes (free motion \vs pushing) increases the prediction MSE on Push-T by up to 146\% in the first loop and 98\% in the second. The controller also weighs the memory slots differently across regimes (see \cref{sec:supp_vis} for more analysis and visualizations).

\section{Conclusion}
\label{sec:conclusion}

We have presented \method,  a new model configuration that equips a looped Transformer with memory, pointers, and a controller. Beyond plain looping, which accumulates all information in the residual stream, \method maintains slot-based memory with GRU updates, directs the slots toward distinct representations with pointers constrained by nested masks, and regulates the information highways across loops with adaptive gates. In LeWM, \method improves planning success rate on three control tasks and remains robust at longer horizons and under visual perturbations. Experiments on Qwen3-1.7B/4B further demonstrate that such designs improve question answering accuracy, where plain looping degrades it. We hope this work inspires future work on the configuration design of looped Transformers.

\section*{AI Use Statement}
We used Anthropic Claude and OpenAI ChatGPT for language editing, AI-assisted coding, and scholarly navigation, such as identifying related work. We did not use generative AI tools for research ideation or to draft any figures or sections of the paper. We reviewed all AI-assisted work, including checking
that every LLM-polished passage preserved our intended meaning and verifying AI-assisted code for correctness before using it in our experiments. We take responsibility for the final content of this
work, including any text or artifacts produced with the aid of generative AI.

{
    \small
    \bibliographystyle{ieeenat_fullname}
    \bibliography{main}
}

\clearpage
\appendix
\clearpage
\twocolumn[
\begin{center}
    {\LARGE\bfseries Appendix}
\end{center}
\vspace{1em}
]
\section{Architecture and Implementation Details}
\label{sec:supp_impl}

\paragraph{\method{} for LLMs.}
\Cref{alg:llmloop} extends \method{} to pretrained language models with frozen backbone weights. We divide the model into three parts: a prelude (layers $1$ to $a-1$), a looped block (layers $a$ to $b$), and a coda (layers $b+1$ to $L$). The prelude and coda each run once, as in the original model, while the middle block is repeated $K$ times with shared weights and gated updates.

Each pass involves three steps. First, the \textbf{memory read} uses masked cross-attention to extract information from the hidden states entering the current pass. The mask $\Mmask$ divides the token sequence into \emph{non-overlapping} blocks, assigning each memory slot to a distinct block and restricting its attention to the corresponding tokens. Second, the \textbf{memory write} integrates the attended information into each learnable slot through a GRU, selectively retaining existing memory contents or incorporating new information. Third, the \textbf{controller} attends to the updated memory slots to generate a gate for each looped layer and token position. These gates regulate information flow through highway updates, determining how much of the existing hidden representation is preserved or replaced by the layer's new update.

\begin{figure*}[t]
\centering
\includegraphics[width=0.49\textwidth]{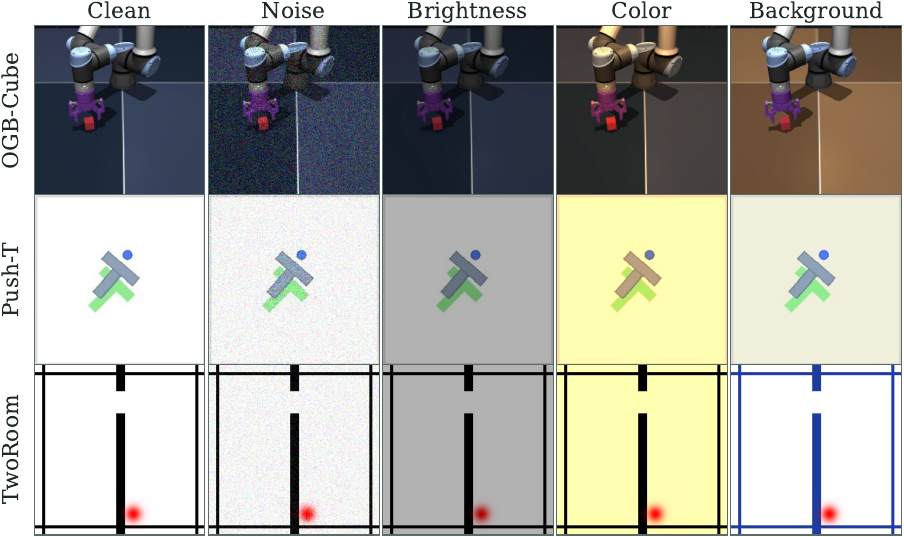}\hfill
\includegraphics[width=0.49\textwidth]{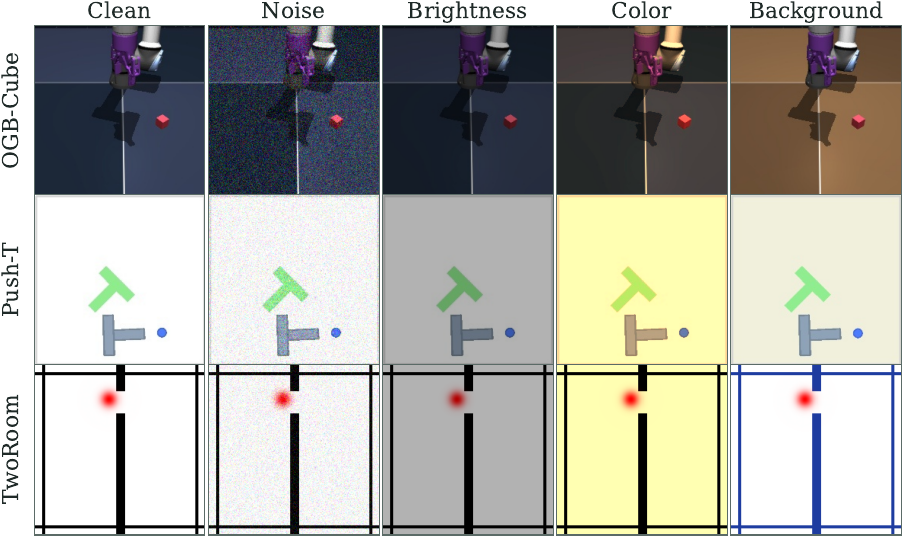}
\caption{Examples of the visual shifts, for two evaluation episodes per task (left and right). Each row shows the start observation of one episode, clean and under the four shifts of \cref{tab:supp_shifts}.}
\label{fig:supp_shifts}
\vspace{-0.3cm}
\end{figure*}

We make \emph{two main adaptations} to \method{} for pretrained LLMs. First, memory is updated on every pass. A world model separates perception from prediction: a visual encoder processes real observations, while the predictor rolls out future states based on the encoded representations. Memory reads the encoder's patch tokens, which remain fixed throughout the imagined rollout and across loop passes, so a single update from the real observation suffices. In contrast, an LLM does not have this separation between perception and prediction. Instead, the same Transformer layers process the input text and predict the next token, without a separate encoder providing fixed representations for memory. The memory therefore reads directly from the model's hidden states, which evolve across loop passes. We consequently update memory on every pass to capture these evolving representations. Moreover, since the LLM backbone is frozen, repeatedly updating the learnable memory allows it to capture and refine information from these evolving representations. 

Second, gates are generated from memory alone. In the world model, memory captures information from real visual observations, while the predictor state evolves during imagined rollouts. The controller therefore uses both memory and predictor-state information to adapt its gates across passes. In contrast, the LLM updates memory directly from the hidden state entering each pass, so the updated memory already reflects the evolving predictor state. We therefore generate gates solely from memory. Moreover, the temporal-difference term is particularly relevant to physical dynamics, where differences between consecutive latent states can encode motion-related information, such as velocity. In contrast, differences between neighbouring token representations have no direct physical interpretation in language reasoning. We therefore omit both the state and temporal-difference terms:
\begin{align}
  \text{World model:}\quad
  \vect{g}^{(k)} &=
  \operatorname{Controller}\big(\Smem,\,\underline{\vect{h}^{(k-1)}}\big),\\
  \text{LLM:}\quad
  \vect{g}^{(k)} &=
  \operatorname{Controller}\big(\underline{\Smem^{(k)}},\Mmask\big),
  \end{align}
  where $\Smem^{(k)}$ is the memory re-read from $\vect{h}^{(k-1)}$.

\begin{algorithm}[t]
  \caption{\method{} for LLM. Layers $a,\ldots,b$ are repeated $K$ times;
  only the \textcolor{memorycolor}{memory} and the
  \textcolor{controlcolor}{controller} are trained.}
  \label{alg:llmloop}
  \small
  \begin{algorithmic}[1]
  \REQUIRE Tokens $x_{1:T}$, memory $\Smem$, causal block mask
  $\Mmask$
  \STATE $\vect{h}^{(0)}\leftarrow\operatorname{Layers}_{1:a-1}\big(\operatorname{Embed}(x_{1:T})\big)$
      \hfill $\triangleright$ prelude (frozen)
  \FOR{$k=1,\ldots,K$}
      \STATE
  \textcolor{memorycolor}{$\Smem^{(k)}\leftarrow\operatorname{Write}\big(\Smem,\operatorname{Read}(\Smem,\vect{h}^{(k-1)};\Mmask)\big)$}
      \hfill $\triangleright$ \textcolor{memorycolor}{memory from the looped state}, \cref{eq:masked,eq:gru}
      \STATE \textcolor{controlcolor}{$\vect{g}^{(k)}\leftarrow\operatorname
  {Controller}\big(\Smem^{(k)};\Mmask\big)$}
      \hfill $\triangleright$ \textcolor{controlcolor}{layer-wise gates, causal per position}, \cref{eq:gate}
      \STATE $\vect{h}^{(k)}\leftarrow\operatorname{Layers}_{a:b}\big(\vect{
  h}^{(k-1)};\vect{g}^{(k)}\big)$
      \hfill $\triangleright$ looped block (frozen)
  \ENDFOR
  \STATE \textbf{return} $\operatorname{LMHead}\big(\operatorname{Layers}_{b
  +1:L}(\vect{h}^{(K)})\big)$
      \hfill $\triangleright$ coda (frozen)
  \end{algorithmic}
  \end{algorithm}

\section{World-Model Experimental Details}
\label{sec:supp_wm_setup}

\noindent\textbf{Data and preprocessing.}
All models are trained offline on the pre-collected trajectories of each task, following LeWM~\cite{lewm2026}. Observations are $224\times224$ RGB images. The model operates at a frame skip of five: one model step spans five environment steps, and the action encoder receives the five corresponding actions concatenated into one vector. This reduces the temporal resolution while allowing each prediction step to capture changes over multiple environment steps. Each training sample is a clip of four frames ($n=3$ history frames and one target frame), and the memory is written from the first frame of the clip. This ensures that memory is constructed from an actual observation rather than a predicted future state. We hold out 10\% of the clips for validation.

\noindent\textbf{Training.}
\cref{tab:supp_wm_train} lists the settings shared by all world-model variants. The gates are tied across attention heads on OGB-Cube (one value per head channel, repeated over the heads) and are per channel on Push-T and TwoRoom, as these tasks require more complex rotations to reach the goal than OGB-Cube and thus benefit from finer-grained channel-wise gate control. 

\begin{table}[t]
\centering
\footnotesize
\setlength{\tabcolsep}{4pt}
\caption{Training settings shared by the world-model variants.}
\label{tab:supp_wm_train}
\begin{tabular}{@{}ll@{}}
\toprule
Setting & Value \\
\midrule
Encoder & ViT-Tiny, patch 14, from scratch \\
Embedding dim.\ $D$ & 192 \\
Predictor & 6 layers, 16 heads, AdaLN-Zero \\
Looped layers / loops  & 3--5 / $K$ \\
Memory slots $N_s$ & 4 \\
Optimizer & AdamW, wd $10^{-3}$, clip 1.0 \\
Learning rate & $5\times10^{-5}$, warmup + cosine \\
Batch / epochs & 128 clips / 10 \\
SIGReg weight $\beta$ & 0.1 (1024 projections) \\
\bottomrule
\end{tabular}
\vspace{-0.5cm}
\end{table}

\noindent\textbf{Planning protocol (evaluation).}
We evaluate the checkpoint from the final epoch (epoch 10). Each episode starts from a state drawn from a dataset trajectory, and the goal image is the frame $5T$ environment steps later in the same trajectory. CEM~\cite{rubinstein1999cem} samples 300 action sequences per iteration, runs 30 iterations, and refits on the top 30. In the standard setting ($T$=5), the goal is 25 environment steps ahead and the episode budget is 50 environment steps. For the longer horizons $T\in\{7,9,15,20\}$, the goal is $5T$ steps ahead, the budget is $10T$ steps, and the planner replans after every 5 model steps. We report the success rate over 200 episodes for each of 3 evaluation seeds (42, 43, 44). For a given seed, every model is evaluated on the same episodes with the same planner noise, so the outcomes are paired.

\noindent\textbf{Visual shifts.}
All shifts are applied at test time only, to both the observation and the goal image; no model is trained with them. Image-level shifts modify the rendered frame, while simulator-level shifts change one appearance factor of the environment and re-render both images (\cref{tab:supp_shifts}). 

\begin{table}[!b]
\centering
\footnotesize
\setlength{\tabcolsep}{4pt}
\caption{Visual shifts used at test time. Pixel values are in $[0,1]$.}
\label{tab:supp_shifts}
\begin{tabular}{@{}ll@{}}
\toprule
Shift & Definition \\
\midrule
Noise & Gaussian, $\sigma$=0.10, new draw per frame \\
Brightness & All pixels $\times$0.7 \\
Color & Red $\times$1.3, blue $\times$0.7 (warm tint) \\
Background & Simulator re-render, new color of the \\
 & floor (Cube) / background (Push-T) / walls (TwoRoom) \\
\bottomrule
\end{tabular}
\end{table}

\begin{table*}[t]
\centering
\caption{Absolute planning success rate (\%) at longer horizons $T$ and under the visual shifts of \cref{tab:supp_shifts}, without retraining. TwoRoom has no $T$=20, since its episodes are too short for a goal that far ahead. The best result of each setting is in bold.}
\footnotesize
\label{tab:supp_abs}
\begin{tabular}{l ccc ccc ccc}
\toprule
& \multicolumn{3}{c}{\textbf{OGB-Cube}} & \multicolumn{3}{c}{\textbf{Push-T}} & \multicolumn{3}{c}{\textbf{TwoRoom}} \\
\cmidrule(lr){2-4}\cmidrule(lr){5-7}\cmidrule(lr){8-10}
\textbf{Setting} & LeWM & Plain loop & \method & LeWM & Plain loop & \method & LeWM & Plain loop & \method \\
\midrule
\rowcolor{tableshade}
\multicolumn{10}{l}{\textbf{\textit{Horizon}}} \\
$T$=5  & 70.5 & 69.0 & \textbf{74.8} & 91.7 & \textbf{93.3} & {93.2} & 86.2 & 85.1 & \textbf{88.6} \\
$T$=7  & 52.2 & 50.0 & \textbf{54.5} & 35.7 & 33.0 & \textbf{37.7} & 72.2 & 70.0 & \textbf{74.5} \\
$T$=9  & 45.8 & 40.3 & \textbf{46.8} & 16.5 & 14.6 & \textbf{18.5} & 45.1 & 40.3 & \textbf{46.5} \\
$T$=15 & 42.0 & 38.7 & \textbf{46.0} & 6.5  & 3.1  & \textbf{9.8}  & 30.7 & 28.6 & \textbf{34.7} \\
$T$=20 & 34.2 & 30.0 & \textbf{42.7} & 4.5  & 2.5  & \textbf{7.3}  & --   & --   & --   \\
\midrule
\rowcolor{tableshade}
\multicolumn{10}{l}{\textbf{\textit{Visual shift ($T$=5)}}} \\
Noise      & 43.5 & 40.1 & \textbf{47.7} & 4.3  & 2.5  & \textbf{5.7}  & 58.0 & 56.3 & \textbf{64.2} \\
Brightness & 41.3 & 32.3 & \textbf{48.9} & 4.8  & 2.1  & \textbf{9.3}  & 36.8 & 35.1 & \textbf{52.0} \\
Color      & 44.5 & 40.0 & \textbf{47.3} & 3.0  & 1.0  & \textbf{26.0} & 17.7 & 15.3 & \textbf{32.9} \\
Background & 32.5 & 28.1 & \textbf{50.0} & 34.5 & 38.7 & \textbf{43.9} & 44.5 & 39.6 & \textbf{51.5} \\
\bottomrule
\end{tabular}
\end{table*}

\section{Additional World-Model Results}
\label{sec:supp_wm_results}

\subsection{Perturbation}
\label{sec:supp_wm_protocol}

\cref{tab:supp_shifts} defines the four visual shifts, and \cref{fig:supp_shifts} shows an example of each on the three tasks. Noise, brightness, and color are image-level shifts applied to the rendered frame before the usual preprocessing; the background shift changes one appearance factor in the simulator and re-renders the observation and the goal. The environment dynamics and the success criterion are unchanged.

\cref{tab:supp_abs} lists the absolute success rates behind the main-paper figures, for every horizon and every visual shift. Each value is the mean over three seeds of 200 episodes; the plain loop and \method use $K$=2 (\cref{fig:exp_delta} in the main paper shows the gain or drop relative to LeWM).

\subsection{Residual-State Growth}
\label{sec:supp_residual}

\cref{fig:intro_state} shows that the residual state of a plain loop grows across loops. \cref{tab:supp_residual} gives the corresponding numbers for \method. We run each frozen model on 256 held-out validation clips and read the state at every loop boundary, where $k$=0 is the input of the looped block. For each clip, we compute the spectral norm of its state matrix $\mathbf{H}^{(k)}\in\mathbb{R}^{3\times D}$ and average over clips. With plain looping, the spectral norm rises monotonically, by a factor of 1.6 on OGB-Cube and 2.7 on TwoRoom after eight loops. With \method, it decreases on OGB-Cube and stays within a narrow range on TwoRoom. The models trained with $K$=2 show the same pattern: from loop input to loop output, the plain loop goes from 28.3 to 36.4 on OGB-Cube and from 27.7 to 55.5 on TwoRoom, whereas \method goes from 21.7 to 15.7 and from 22.2 to 23.0.

\begin{table}[!b]
\centering
\small
\caption{Spectral norm of the residual state at loop boundary $k$ for models trained with $K$=8 loops ($k$=0 is the input of the looped block).}
\label{tab:supp_residual}
\setlength{\tabcolsep}{5pt}
\begin{tabular}{@{}llccccc@{}}
\toprule
Task & Model & $k$=0 & 2 & 4 & 6 & 8 \\
\midrule
\multirow{2}{*}{OGB-Cube} & Plain loop & 26.6 & 28.6 & 32.9 & 38.1 & 43.6 \\
 & \method & 23.5 & 18.4 & 15.7 & 14.0 & 12.9 \\
\midrule
\multirow{2}{*}{TwoRoom} & Plain loop & 24.8 & 30.2 & 41.7 & 54.9 & 67.8 \\
 & \method & 19.7 & 18.4 & 19.6 & 19.9 & 19.6 \\
\bottomrule
\end{tabular}
\end{table}

\subsection{Qualitative Planning Examples}
\label{sec:supp_qualitative}

\begin{figure*}[t]
\centering
\includegraphics[width=0.90\textwidth]{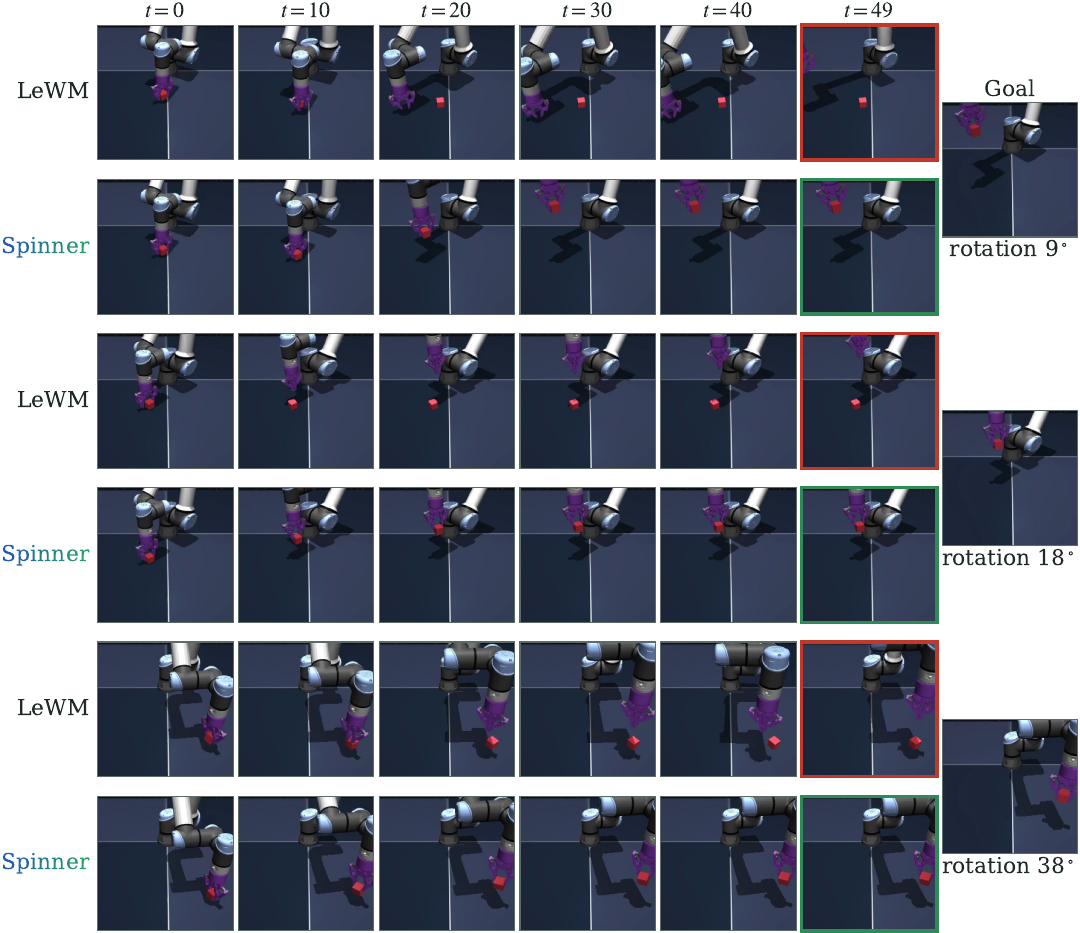}
\caption{Executed planning trajectories on OGB-Cube for LeWM and \method at environment step $t$, for three episodes with increasing required cube rotation. The goal image is shown on the right. A red frame marks a failed episode and a green frame a successful one. The episodes are selected among those where \method succeeds and LeWM fails.}
\label{fig:supp_filmstrip}
\end{figure*}

\cref{fig:supp_filmstrip} shows executed planning trajectories on OGB-Cube for LeWM and \method in the standard setting (goal 25 environment steps ahead, budget of 50 steps). All frames are rendered by the environment; nothing is decoded from the latent space. The three episodes are chosen among those in which \method succeeds and LeWM fails for the same start state, goal, and planner noise, and they differ in the cube rotation required from start to goal ($9^\circ$, $18^\circ$, and $38^\circ$). In these episodes, LeWM releases or loses the cube before it reaches the goal pose, whereas \method keeps the cube in the gripper and brings it to the goal.

\subsection{Component Analysis and Visualizations}
\label{sec:supp_vis}

\begin{figure*}[t]
\centering
\includegraphics[width=0.85\textwidth]{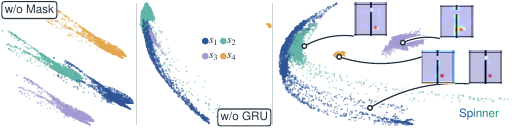}
\caption{PCA of memory slots on TwoRoom, colored by slot. Insets overlay the pointer attention of each slot on a frame.}
\label{fig:supp_slot_pca_tworoom}
\end{figure*}

\noindent\textbf{Slot contents.}
We test which physical state can be read from each memory slot on OGB-Cube with frozen probes. The targets are the cube position, the cube yaw, the end-effector position, the end-effector yaw, and the gripper opening; each yaw is encoded by its cosine and sine, and all targets are standardized on the training frames. We use 30{,}000 frames for training and 5{,}000 for testing, split by episode so that no episode appears in both sets. The probe is a residual MLP trained for 30 epochs with AdamW (learning rate $3\times10^{-3}$, weight decay $10^{-3}$, batch size 256), and we report the held-out $R^2$. The features are each slot and the LeWM frame embedding $\mathbf{z}_t$ of the same frames.
Positions and the gripper opening are recovered almost perfectly from every feature, so they do not separate the representations. The difference is in orientation: the cube yaw reaches $R^2$=0.57--0.73 from a single slot against 0.27 from $\mathbf{z}_t$, and the end-effector yaw 0.82--0.97 against 0.40. A linear probe shows the same ordering (cube yaw 0.30--0.43 from a slot against 0.06 from $\mathbf{z}_t$). 

\noindent\textbf{Slot similarity on TwoRoom.}
\cref{fig:supp_slot_pca_tworoom} repeats the slot visualization of \cref{fig:exp_slot_pca} (main paper) on TwoRoom (3{,}000 frames). Here the four slots without the mask form separate clouds, but this separation is only a constant offset between the learned slot queries: after centering each slot over the frames, every slot is a \emph{linear function} of $s_1$ ($R^2$=1.00 for $s_2$, $s_3$, and $s_4$) and varies along the same principal direction (absolute cosine 1.00). With \method, the slots vary along different directions (absolute cosine with $s_1$ of 0.85, 0.17, and 0.80) and $s_2$ is only partly predictable from $s_1$ ($R^2$=0.79).

\begin{figure*}[t]
\centering
\includegraphics[width=0.49\textwidth]{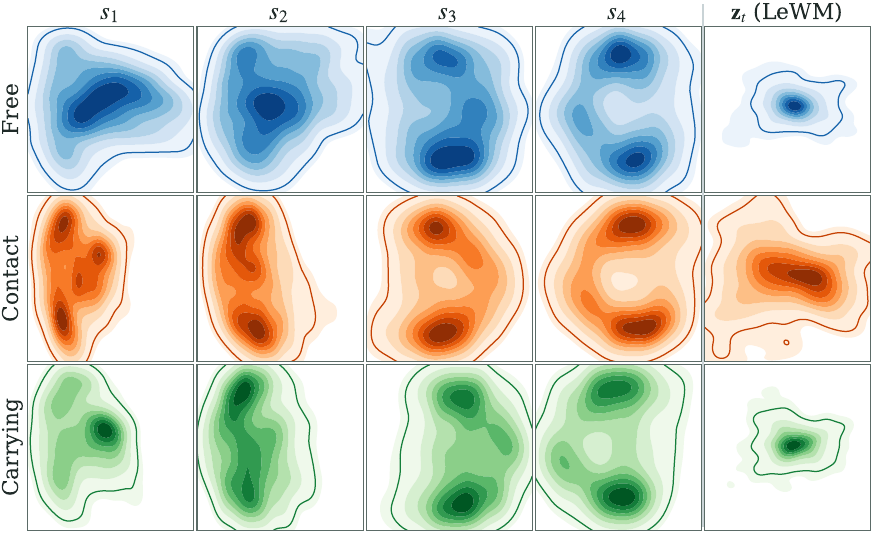}\hfill
\includegraphics[width=0.49\textwidth]{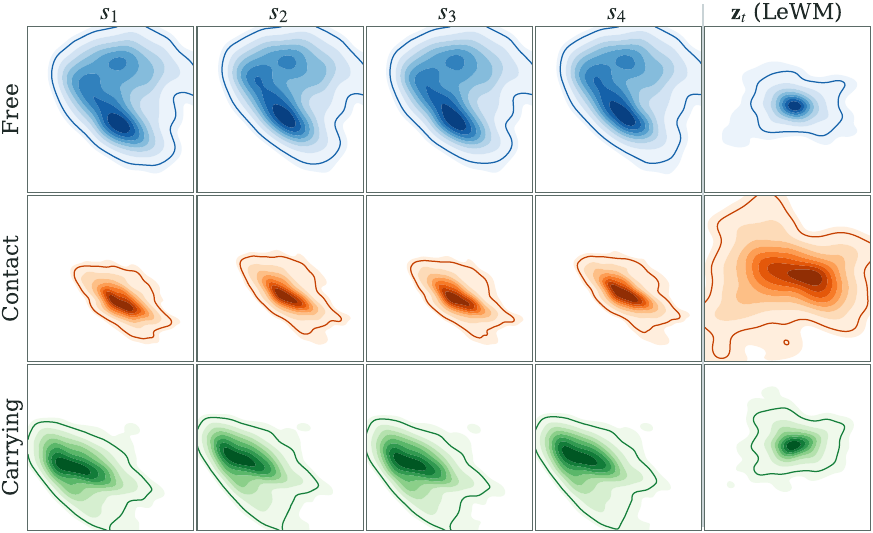}
\caption{KDE of the memory slots on OGB-Cube per regime (free motion, contact, carrying), for \method (left) and for the variant without the mask (right). The last column is the LeWM frame embedding $\mathbf{z}_t$ of the same frames.}
\label{fig:supp_kde_cube}
\end{figure*}

\begin{figure*}[t]
\centering
\includegraphics[width=0.49\textwidth]{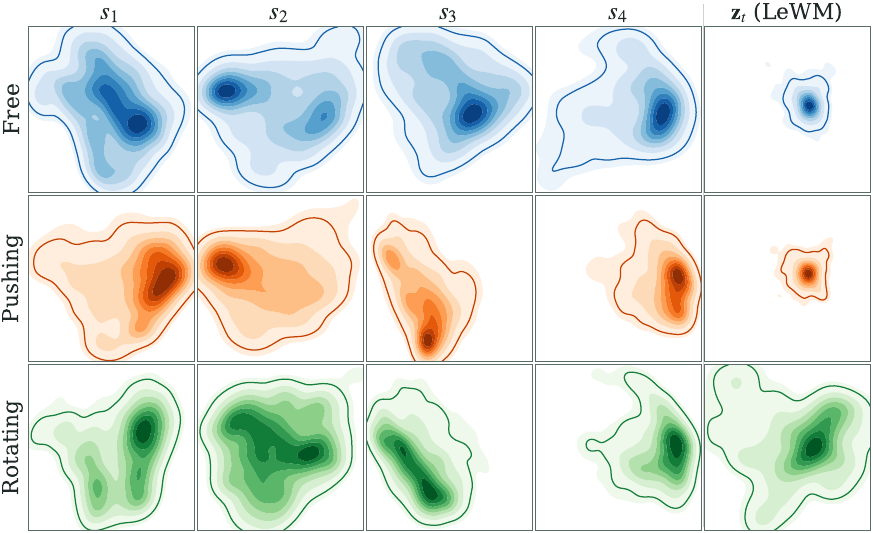}\hfill
\includegraphics[width=0.49\textwidth]{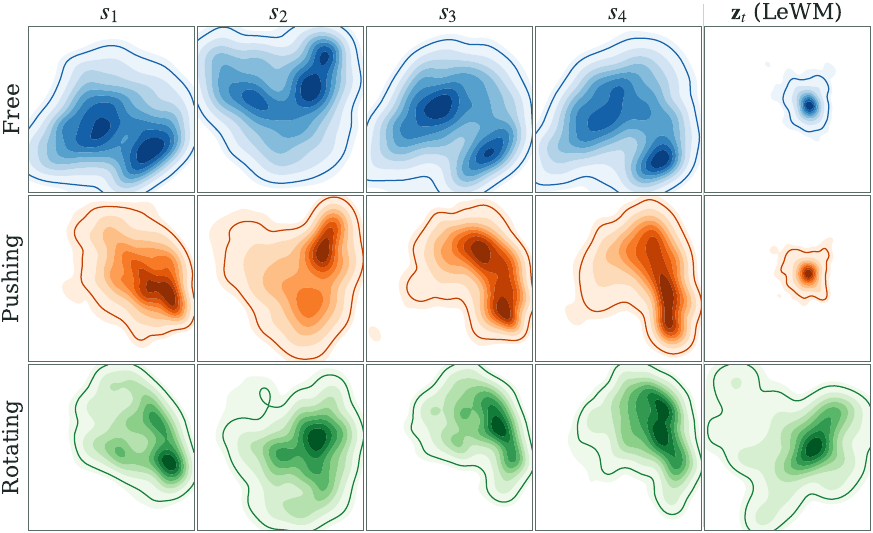}
\caption{KDE of the memory slots on Push-T per regime (free motion, pushing, rotating), for \method (left) and for the variant without the mask (right). The last column is the LeWM frame embedding $\mathbf{z}_t$ of the same frames.}
\label{fig:supp_kde_pusht}
\end{figure*}

\begin{figure*}[t]
\centering
\includegraphics[width=0.49\textwidth]{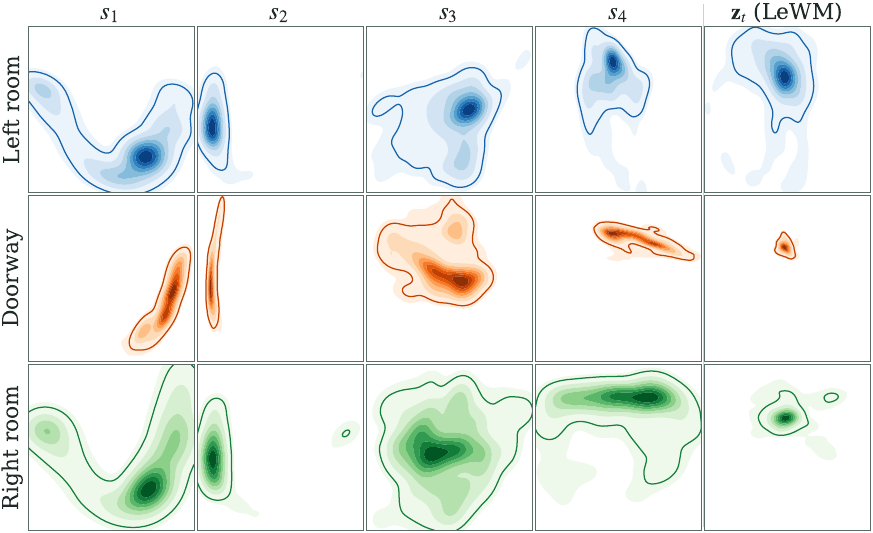}\hfill
\includegraphics[width=0.49\textwidth]{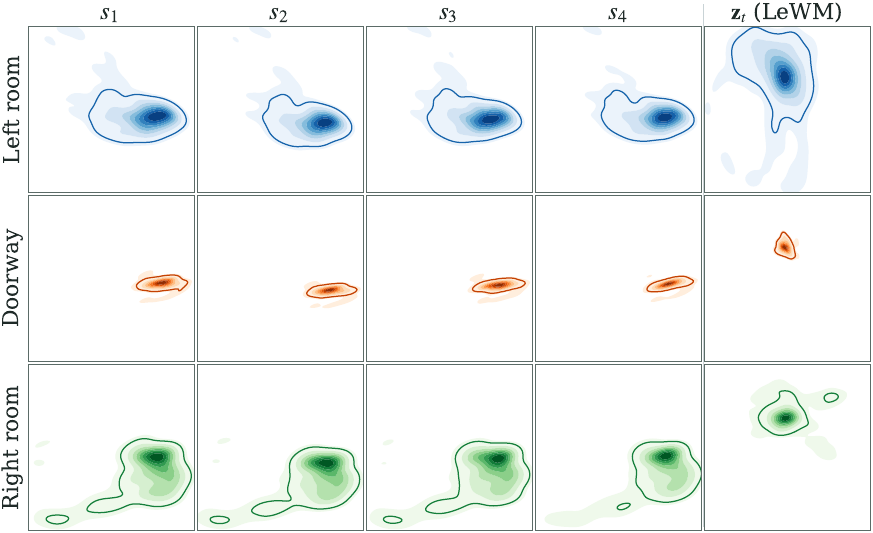}
\caption{KDE of the memory slots on TwoRoom per regime (left room, doorway, right room), for \method (left) and for the variant without the mask (right). The last column is the LeWM frame embedding $\mathbf{z}_t$ of the same frames.}
\label{fig:supp_kde_tworoom}
\vspace{-0.3cm}
\end{figure*}

\noindent\textbf{Slot distributions across regimes.}
\cref{fig:supp_kde_cube,fig:supp_kde_pusht,fig:supp_kde_tworoom} extend \cref{fig:exp_slot_regime} (main paper) to all three tasks and compare \method with the variant without the mask. We sample 1{,}500 validation frames per regime. Each column is projected onto the first two principal components of that vector, fitted on all regimes together and shared along the column, and each panel shows the Gaussian KDE of one regime, scaled to its own maximum. With \method, the four slots have different distributions, and each of them changes with the regime. Without the mask, the four slots have nearly the same distribution in every regime on OGB-Cube and TwoRoom, and similar ones on Push-T, which is consistent with the slots collapsing onto the same content.

\begin{figure*}[t]
\centering
\includegraphics[width=0.49\textwidth]{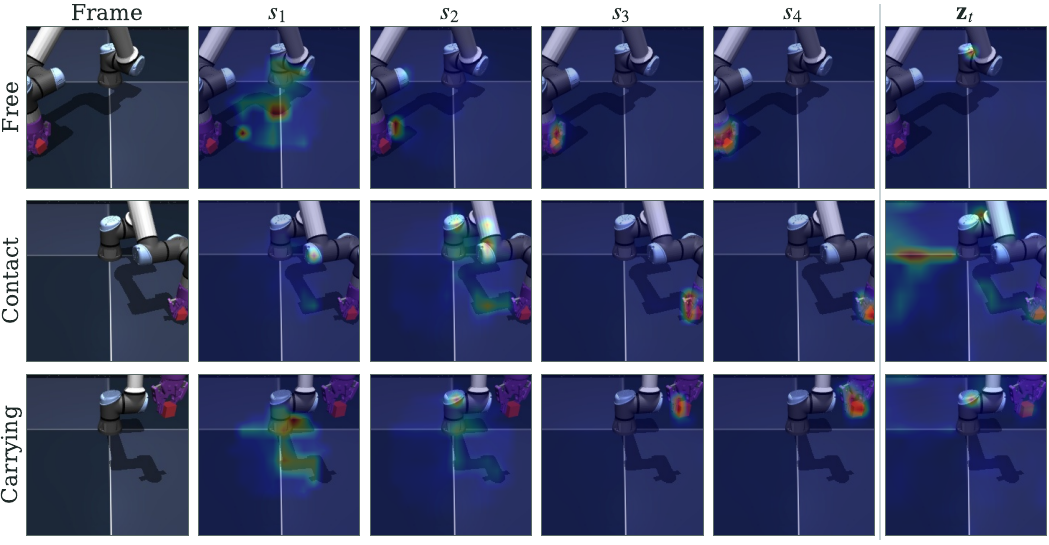}\hfill
\includegraphics[width=0.49\textwidth]{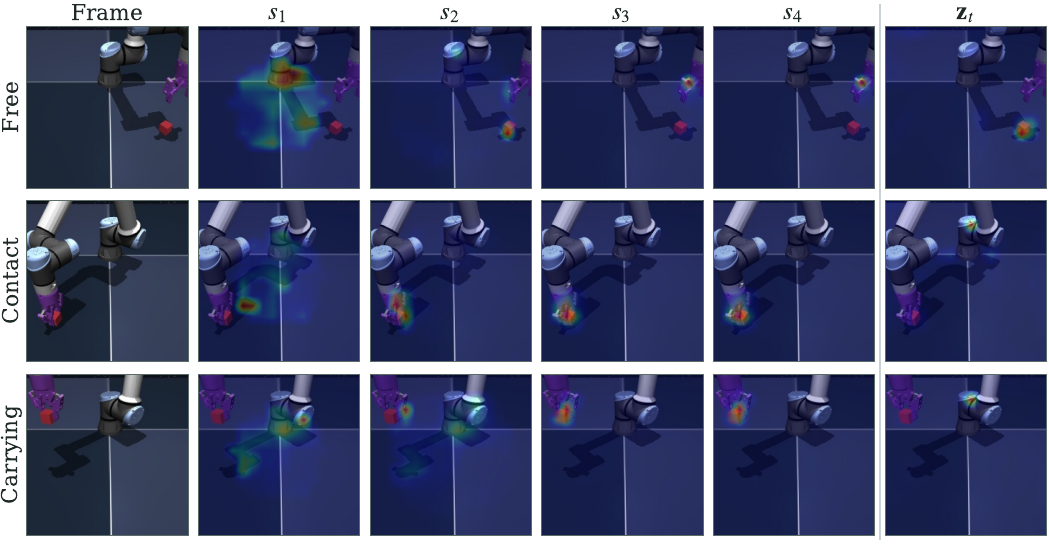}
\caption{Pointer attention of the memory slots $s_1$--$s_4$ on OGB-Cube, for one frame of each regime (free motion, contact, carrying) and two sets of frames. The last column is the attention of the encoder's class token, from which $\mathbf{z}_t$ is computed. Warmer colors indicate higher attention weights.}
\label{fig:supp_pointer_cube}
\end{figure*}

\begin{figure*}[t]
\centering
\includegraphics[width=0.49\textwidth]{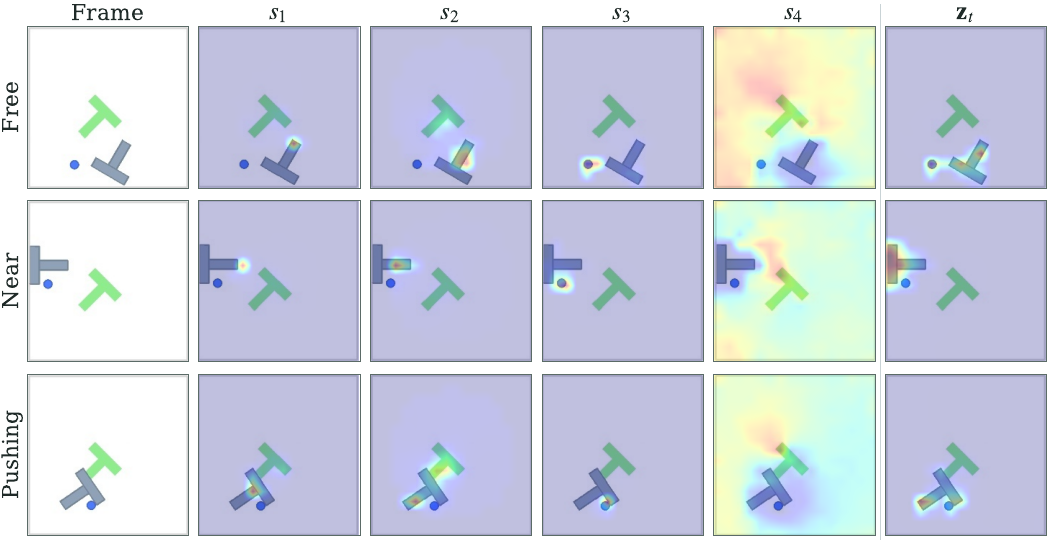}\hfill
\includegraphics[width=0.49\textwidth]{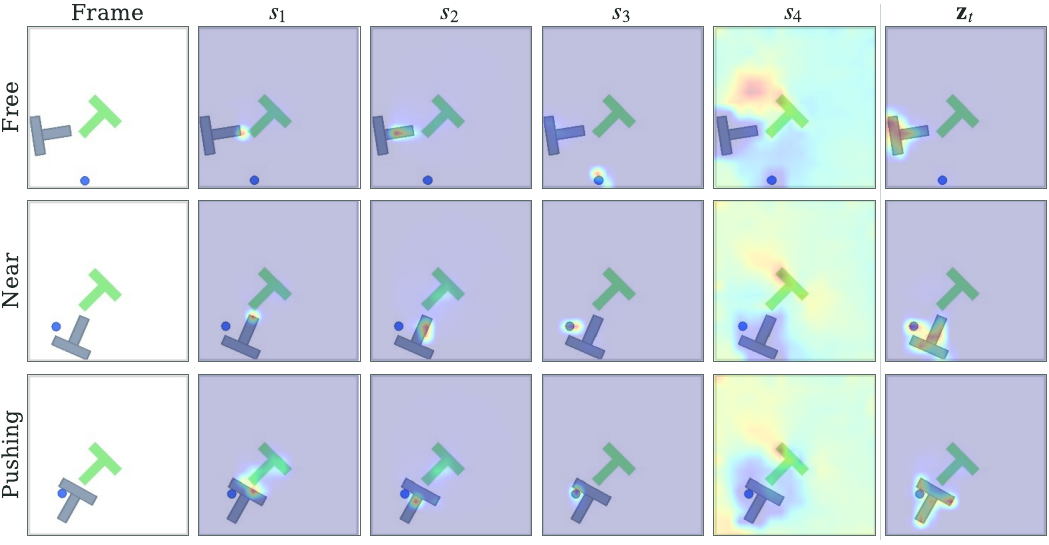}
\caption{Pointer attention of the memory slots on Push-T, for one frame of each regime (agent far from the block, near it, and pushing it) and two sets of frames. Columns as in \cref{fig:supp_pointer_cube}.}
\label{fig:supp_pointer_pusht}
\end{figure*}

\begin{figure*}[t]
\centering
\includegraphics[width=0.49\textwidth]{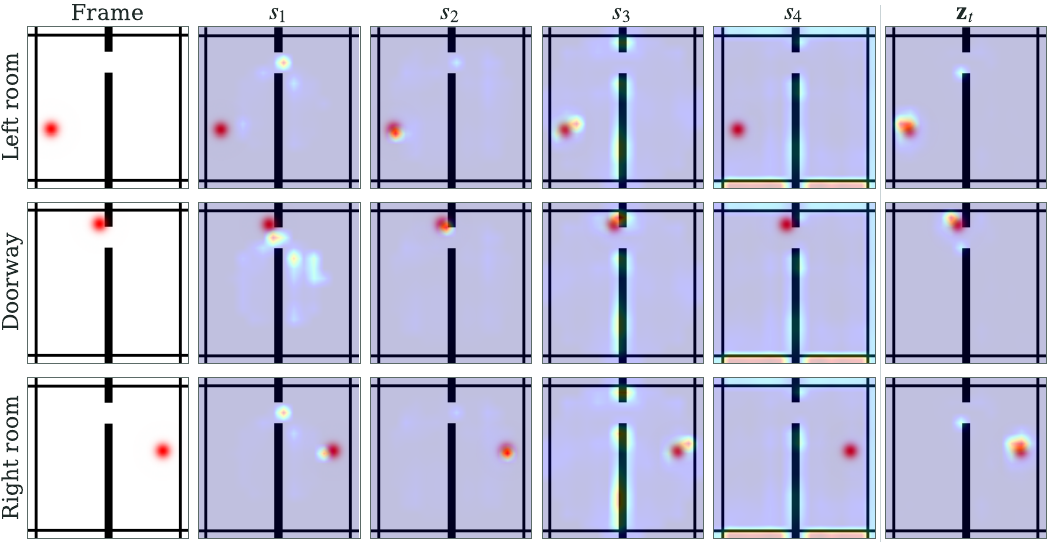}\hfill
\includegraphics[width=0.49\textwidth]{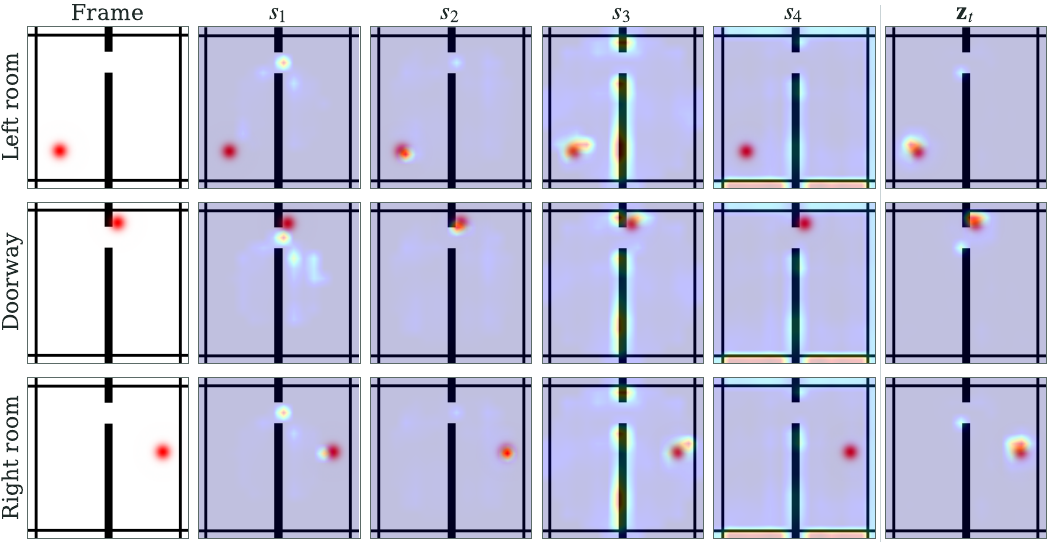}
\caption{Pointer attention of the memory slots on TwoRoom, for one frame of each regime (left room, doorway, right room) and two sets of frames. Columns as in \cref{fig:supp_pointer_cube}.}
\label{fig:supp_pointer_tworoom}
\end{figure*}

\noindent\textbf{Pointer attention.}
\cref{fig:supp_pointer_cube,fig:supp_pointer_pusht,fig:supp_pointer_tworoom} show the pointer attention of the four slots on the three tasks, with one frame per regime and two sets of frames per task. Each slot map is the cross-attention of that slot over the patch tokens, averaged over heads and divided by its own maximum. The last column shows, for comparison, the attention of the encoder's class token over the patches in the last layer, from which the frame embedding $\mathbf{z}_t$ is computed. The frames are taken from random validation frames, among those in which the four slot maps differ the most within each regime. On OGB-Cube, $s_1$ is restricted to the central region and attends to the arm base and its shadow, while $s_2$ to $s_4$ follow the gripper and the cube. On Push-T, $s_1$ to $s_3$ attend to different parts of the block and to the agent, and $s_4$ covers the rest of the scene, including the target. On TwoRoom, $s_1$ and $s_2$ attend to the agent and the door, $s_3$ to the wall and the agent, and $s_4$ to the borders. The class token, in contrast, concentrates on one or two locations.

\noindent\textbf{Control across physical regimes.}
(1) \emph{Regimes.} We assign each clip to a regime from the ground-truth state of its context frames. On Push-T, a clip is \emph{free} if the block moves less than 1 pixel and turns less than $1^\circ$ between the last two context frames; otherwise it is \emph{rotating} if the turn, multiplied by a lever arm of 30 pixels, exceeds the shift, and \emph{pushing} if not. We sample 1{,}000 clips per regime.
(2) \emph{Intervention.} For clips of one regime, we replace the gates of a single loop $k$ by the mean gates of another regime, keep everything else unchanged, and measure the relative increase in the next-embedding prediction MSE.
(3) \emph{Results.} On Push-T, exchanging the gates between free motion and contact is costly in both directions: free clips lose 146\% (loop 1) and 37\% (loop 2) with pushing gates, and pushing clips lose 107\% and 98\% with free gates. Exchanging the gates between pushing and rotating, which both involve contact, changes the error by at most 8\%. The gates therefore separate regimes with different dynamics and are shared between regimes with similar dynamics.

\begin{figure}[ht]
\centering
\includegraphics[width=0.98\columnwidth]{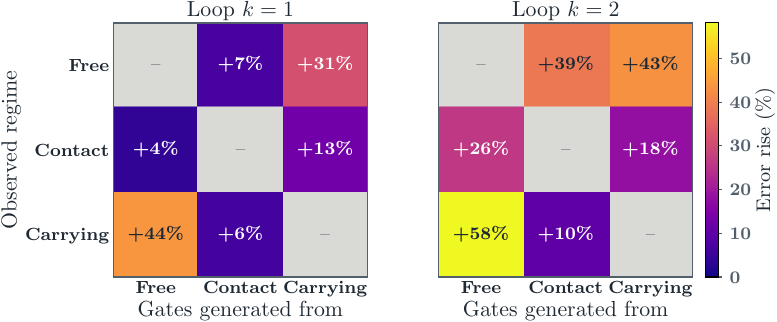}
\caption{Gate swap on OGB-Cube. For clips of each observed regime (rows), the gates of one loop are replaced by the mean gates of another regime (columns). Each cell is the resulting increase in next-embedding prediction error, relative to the clips' own gates; the diagonal is the unswapped control.}
\label{fig:supp_gate_swap_cube}
\vspace{-0.5cm}
\end{figure}
On OGB-Cube, we define the regimes from the gripper contact and the cube height at the last context frame: \emph{free} (no contact, cube on the table), \emph{contact} (gripper touching the cube, cube on the table), and \emph{carrying} (cube lifted above 4\,cm). \cref{fig:supp_gate_swap_cube} shows the same intervention. The two regimes with the most different dynamics, free motion and carrying, are also the least interchangeable: carrying clips lose 44\% (loop 1) and 58\% (loop 2) with free-motion gates, and free clips lose 31\% and 43\% with carrying gates. Contact lies between the two, and its gates are closer to those of carrying than to those of free motion. In both directions, the second loop is more sensitive to the swap than the first (\eg 7\% \vs 39\% for free clips with contact gates), which suggests that the later loop applies more regime-specific updates.

\begin{wrapfigure}{r}{0.45\columnwidth}
\vspace{-2ex}
\centering
\includegraphics[width=0.45\columnwidth]{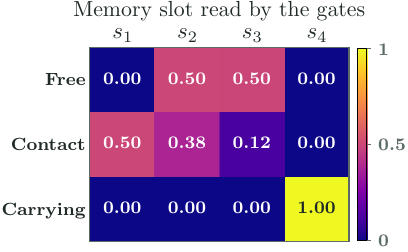}
\caption{Attention of the controller on each memory slots on OGB-Cube.}
\label{fig:supp_gate_slots}
\vspace{-6ex}
\end{wrapfigure}

(4) \emph{Slots read by the controller.} \cref{fig:supp_gate_slots} shows the attention of the controller's memory query over the four slots on OGB-Cube, averaged over heads and looped layers,
for one frame of each regime (free motion, contact, and carrying). 
The controller reads $s_2$ and $s_3$ in free motion, mainly $s_1$ and $s_2$ at contact, and $s_4$ when carrying the cube.

\subsection{Further Ablations}
\label{sec:supp_ablations}

\noindent\textbf{Controller inputs.}
The controller builds each gate from two terms: a memory term that reads the slots, and a state term that reads the predictor state and its temporal difference. To measure the state term, we train the controller without it, so that the gates depend on the memory alone. On OGB-Cube this lowers the success rate by 1.2 points at $K$=2, 1.0 at $K$=3, and 3.2 at $K$=4. The memory term therefore provides the main contribution, while the state term consistently offers additional gains across all $K$.

\noindent\textbf{Access to patch tokens.}
Unlike LeWM, \method reads the patch tokens of the observed frame, so one may ask whether its gain comes from this additional input alone. Two ablations in the main paper indicate that it does not. First, with a single slot ($N_s$=1, \cref{tab:exp_slots} of main paper), the model still reads all patch tokens and passes them to the predictor through the gates, yet it falls below LeWM on OGB-Cube (68.3 \vs 70.5) and Push-T (90.8 \vs 91.7) and is only slightly above it on TwoRoom (86.8 \vs 86.2). Second, the variant without the mask and the GRU (\cref{fig:exp_ablation} of main paper) also has full access to the patch tokens through four slots, but its average gain is 0.7 points, against 2.5 for \method. Access to patch information is therefore not sufficient by itself; the gain depends on how the pointer separates information across slots and how memory is updated.

\noindent\textbf{Mask variants.}
The nested mask allows slot $s_k$ to attend to the first $k/N_s$ of patch tokens under a fixed ordering. We use a center-out ordering, where $s_1$ attends to the central region and $s_{N_s}$ to the entire image. To isolate the mask, all variants in \cref{tab:supp_mask} are trained without the GRU update, so they differ only in the mask. Removing the mask reduces planning success by 1.9 points on OGB-Cube at $K$=2. We also evaluate a raster-scan ordering, where $s_1$ attends to the top rows rather than the image center. On OGB-Cube, this reduces success by 1.1 points, suggesting that the center-out ordering is more effective than raster scanning for visual inputs.

\noindent\textbf{Regularizing the slots instead of masking them.}
An alternative way to keep the slots from collapsing onto each other is a loss term rather than a mask. We test this on OGB-Cube by applying SIGReg to the concatenation of the $N_s$ slots of each frame, with samples taken over the batch and a weight of 0.09, which penalizes slots that carry the same information. The regularizer lowers planning success by 5.0 points. The mask, in contrast, adds no loss term and no hyperparameter, and does not constrain the distribution of the slots.

\noindent\textbf{Cost.}
\cref{tab:supp_cost} compares model size and planning time on OGB-Cube. \method adds 1.0M parameters to LeWM and executes the same nine layers as the plain loop. One plan takes 1.38\,s against 0.81\,s for LeWM (1.70$\times$) and 1.04\,s for the plain loop, so the memory, pointers, and controller add about a third on top of looping itself. This is still cheaper than adding untied layers: the predictor needs 1.96\,s per plan (2.42$\times$) and 9.8M more parameters than \method, and reaches a lower success rate (\cref{tab:exp_depth} in the main paper).

\begin{table}[t]
\centering
\caption{Mask variants on OGB-Cube. Success rate (\%) at $T$=5 with $K$=2, with the change \vs LeWM in parentheses. All variants are trained \emph{without} the GRU update, so that only the mask differs.}
\label{tab:supp_mask}
\begingroup
\providecommand{\cmark}{$\checkmark$}
\providecommand{\xmark}{$\times$}
\renewcommand{\arraystretch}{0.9}
\small
\setlength{\tabcolsep}{7pt}
\begin{tabular}{lccl}
\toprule
\textbf{Variant} & \textbf{Nested} & \textbf{Ordering} & \textbf{Success (\%)} \\
\midrule
LeWM                 & --     & --          & 70.5 \\
\midrule
No mask              & \xmark & --          & 72.0~\gain{+1.5} \\
Raster-scan mask     & \cmark & raster      & 72.8~\gain{+2.3} \\
\oursrow
Center-out mask      & \cmark & center-out  & \textbf{73.9}~\gain{+3.4} \\
\bottomrule
\end{tabular}
\endgroup
\end{table}

\section{Training and Evaluation Details for LLM}
\label{sec:supp_llm}

\noindent\textbf{Training.}
We use Qwen3-1.7B (28 layers, hidden size 2048) and Qwen3-4B (36 layers, hidden size 2560). All backbone weights are frozen and run in bfloat16. A window of six consecutive layers is looped $K$=3 times: layers 12--17 for 1.7B and 15--20 for 4B . The memory uses 64 slots that each read a block of 32 tokens for 1.7B, and 128 slots with blocks of 16 tokens for 4B. The controller uses one learnable query that attends only to the slots whose blocks end at or before the current position, which keeps the gates causal. Both attention modules use 16 heads of dimension 128 with RMSNorm on queries, keys, and values. The added modules have about 67.5M (1.7B) and 95.1M (4B) trainable parameters.

The first token of each sequence is excluded from the memory read, in both training and evaluation, because it behaves as an attention sink whose hidden state would dominate the slots' attention. On Qwen3-1.7B at the input of the looped window, its norm is about $100\times$ that of ordinary tokens (median 14{,}000 versus 140), about 70\% of its energy after RMSNorm lies in a single channel, and its direction differs from that of other tokens (cosine similarity to the typical token of 0.11 versus 0.70). This holds for the first position regardless of the word, so it is a property of the position and not of the token. The frozen backbone still processes the first token; only the memory read masks it.

Training uses the FineWeb-Edu \texttt{sample-10BT} subset~\cite{lozhkov2024finewebedu}. Documents are joined with the end-of-text token and packed into sequences of 2048 tokens. We use 100M tokens in a single pass, about 1\% of the sample, and no benchmark data. The objective is the next-token cross-entropy over all positions. Both models use AdamW with $(\beta_1,\beta_2)=(0.9,0.95)$ and no weight decay, a peak learning rate of $10^{-4}$ with 100 linear warmup steps and cosine decay to $10^{-5}$, a batch of 8 sequences with 4 accumulation steps (65{,}536 tokens per optimizer step), 1{,}526 optimizer steps, and gradient clipping at a global norm of 1.0.

\noindent\textbf{Evaluation.}
We evaluate all variants with lm-evaluation-harness using its default task definitions. Every benchmark is multiple choice and is scored without generation: the model computes the log-likelihood of each answer option given the prompt, and the highest-scoring option is the prediction. The benchmarks are MMLU (5-shot, accuracy), HellaSwag (0-shot, length-normalized accuracy), and ARC-Challenge (25-shot, length-normalized accuracy); length normalization divides each option's log-likelihood by its number of characters. Few-shot examples are solved question--answer pairs placed before the test question, separated by blank lines. For MMLU, each of the 57 subjects uses the five examples of its development split as a fixed demonstration set, preceded by the standard subject header, so every test question of a subject sees the same five examples in the same order; accuracy is computed over all 14{,}042 test questions. For ARC-Challenge, 25 examples are drawn uniformly at random without replacement from the training split (1{,}119 questions), independently for each of the 1{,}172 test questions. The sampling seed is fixed (1234), so all compared models receive identical prompts. HellaSwag is evaluated zero-shot on its validation split (10{,}042 examples). No benchmark data is used for training.

\begin{table}[t]
\centering
\caption{Model size and planning cost on OGB-Cube, measured on one NVIDIA A100 GPU with simulator time excluded. \emph{Cost call} is one evaluation of all candidate action sequences; \emph{Plan} is one full CEM optimization (30 iterations of 300 samples at $T$=5). The last column is the planning time relative to LeWM.}
\label{tab:supp_cost}
\resizebox{\columnwidth}{!}{%
\begin{tabular}{@{}lcccc@{}}
\toprule
\textbf{Model} & \textbf{Params} & \textbf{Cost call (ms)} & \textbf{Plan (s)} & \textbf{Rel.} \\
\midrule
LeWM                & 18.0M & 27.1  & 0.81 & 1.00$\times$ \\
Plain loop ($K$=2)  & 18.0M & 34.8  & 1.04 & 1.28$\times$ \\
\oursrow
\method ($K$=2)     & 19.0M & 46.0  & 1.38 & 1.70$\times$ \\
Deeper (2$\times$)  & 28.8M & 65.5  & 1.96 & 2.42$\times$ \\
\bottomrule
\end{tabular}%
}
\end{table}

\begin{table*}[t]
\centering
\caption{Parameter-matched LoRA baseline. Accuracy (\%) on the three benchmarks; Avg.\ is their mean, with the change \vs the frozen backbone in parentheses. $K$=1 is LoRA fine-tuning without looping.}
\label{tab:supp_lora}
\setlength{\tabcolsep}{9pt}
\footnotesize
\begin{tabular}{llcccccl}
\toprule
\textbf{Model} & \textbf{Method} & $K$ & \textbf{Params} & \textbf{MMLU} & \textbf{HellaSwag} & \textbf{ARC-C} & \textbf{Avg.} \\
\midrule
\multirow{6}{*}{Qwen3-1.7B}
& Base    & 1 & --    & 62.63 & 66.48 & 55.38 & 61.50 \\
& LoRA    & 1 & 67.5M & 62.90 & 65.66 & 54.95 & 61.17~\drop{-0.33} \\
& LoRA    & 2 & 67.5M & 62.55 & 65.52 & 54.95 & 61.01~\drop{-0.49} \\
& LoRA    & 3 & 67.5M & 61.81 & 65.54 & 54.61 & 60.65~\drop{-0.85} \\
& \method & 2 & 67.5M & 63.55 & 66.79 & 56.43 & 62.26~\gain{+0.76} \\
& \method & 3 & 67.5M & \textbf{64.21} & \textbf{67.15} & \textbf{56.83} & \textbf{62.73}~\gain{+1.23} \\
\midrule
\multirow{6}{*}{Qwen3-4B}
& Base    & 1 & --    & 72.67 & 69.09 & 66.47 & 69.41 \\
& LoRA    & 1 & 95.0M & 72.42 & 70.97 & 63.14 & 68.84~\drop{-0.57} \\
& LoRA    & 2 & 95.0M & 72.75 & \textbf{71.20} & 62.80 & 68.92~\drop{-0.49} \\
& LoRA    & 3 & 95.0M & 72.58 & 71.07 & 62.03 & 68.56~\drop{-0.85} \\
& \method & 2 & 95.1M & 74.77 & 69.92 & 67.19 & 70.63~\gain{+1.22} \\
& \method & 3 & 95.1M & \textbf{74.82} & 70.30 & \textbf{67.82} & \textbf{70.98}~\gain{+1.57} \\
\bottomrule
\end{tabular}
\end{table*}

\noindent\textbf{Parameter-matched LoRA baseline.}
To separate the effect of \method from that of the added trainable parameters, we train LoRA adapters with the same parameter budget and no memory, pointer, or controller. The backbone stays frozen, and the adapters are applied to seven projections of every layer: the query, key, value, and output projections of the attention, and the gate, up, and down projections of the MLP. We set the rank and scaling to 62 and 124 for Qwen3-1.7B (28 layers) and to 46 and 92 for Qwen3-4B (36 layers), which gives 67.5M and 95.0M trainable parameters, against 67.5M and 95.1M for \method. Training uses the same data and schedule as \method: 100M FineWeb-Edu tokens in sequences of 2048 tokens, 65{,}536 tokens per optimizer step, a peak learning rate of $10^{-4}$ with 100 warmup steps, and no weight decay. With $K$=1 the model is not looped, which is plain LoRA fine-tuning; with $K\geq2$ the same window of layers is repeated $K$ times as in the plain loop.

With the same parameter budget, LoRA does not match \method (\cref{tab:supp_lora}): its average accuracy stays below the frozen backbone at every $K$ and both scales, and looping the adapted layers ($K$=2, 3) brings no consistent gain over $K$=1. \method is higher on MMLU and ARC-C at both scales and on HellaSwag for Qwen3-1.7B. The exception is HellaSwag on Qwen3-4B, where LoRA reaches 71.20 against 70.30 for \method, while it loses more than 3 points on ARC-C in the same runs. The gain of \method therefore does not come from the added trainable parameters alone.

\section{Discussion and Limitations}
\label{sec:supp_limitations}
What memory learns and how it influences computation are important. Unlike external memory (\eg, retrieved documents or stored text), our parametric memory is learned end-to-end and maintains a fixed number of slots, allowing the model to condense useful information without expanding the input context. However, its limited capacity may constrain the information retained over longer or more complex interactions. The quality of these representations also depends on how memory is read and updated. We use a simple nested mask to guide pointer attention and a GRU to selectively retain or overwrite stored content. While effective, both mechanisms are simple, and the center-out ordering assumes that relevant information is concentrated near the image center. Learning more flexible pointers and memory updates remains an interesting direction for future work.

Our world-model implementation writes memory from observed frames and keeps it fixed during imagined rollouts. Extending memory updates to imagined states could enable more adaptive long-horizon prediction, but would also require handling errors accumulated in predicted states. More broadly, memory need not act solely through retrieval or additional context tokens. In Spinner, it directly steers the information highways through the controller, suggesting that memory could play a broader role in shaping a model's forward computation.


\end{document}